# Design, Development, and Preliminary Validation of a Novel 9-DOF Hybrid Manipulator for High-Throughput Agricultural Operations

Md Masiat Roushan Masrafee, Hussein Gharakhani, Ammar Hadwan, Ashan Madumal, Faiza Akram

Mississippi State University

Mississippi State, MS 39762, USA

## Abstract

Multiple robotic arms can improve agricultural throughput through simultaneous target handling, but their size, structural mass, and workspace requirements limit their integration within dense crop canopies. To address this challenge, this study presents the design, development, and laboratory evaluation of a novel nine-degree-of-freedom (DOF) hybrid robotic manipulator combining a shared 3-DOF Cartesian gantry with two compact 3-DOF mini-arms. Each mini-arm incorporates two revolute joints and a telescopic prismatic joint, allowing neighboring targets at different depths to be reached concurrently from a common gantry position. A Denavit-Hartenberg kinematic model and analytical inverse kinematics were integrated with YOLO11n target detection, stereo vision, and motion control. A task planner identified target pairs reachable from a shared gantry position and coordinated their execution. Across three laboratory accuracy tests, the mean 3D tip positioning error was 8.49 mm, with 86.7% of individual reaches and 73.3% of paired reaches satisfying the predefined ±10 mm tolerance along all three axes. In separate timing experiments involving 39 target positions across four layouts, dual-arm operation reduced the total completion time from 797.4 to 480.0 s compared with sequential single-arm operation. This corresponded to a 39.8% reduction in completion time and a 66.1% increase in target-reaching throughput. These findings demonstrate the potential of compact mini-arms operating on a shared gantry to increase reaching throughput without duplicating full-size positioning structures, providing a foundation for developing multi-arm agricultural robots capable of approaching neighboring fruit within dense crop canopies.

# 1 Introduction

In fiscal year 2025, only 182 of more than 415,000 U.S. seasonal agricultural positions advertised through the H-2A program received a domestic applicant [1]. Persistent labor shortages, rising labor costs, and the need to improve harvesting productivity have accelerated the development of robotic harvesting systems [2], [3]. A conventional single-arm harvester with one picking tool reaches fruits sequentially, even when several grow close together. For single-arm apple and citrus harvesters, reported picking cycle times ranged from 3 to 14.3 seconds per fruit [4]. An articulated arm can offer more approach angles than a three-axis Cartesian arm [5], while a multi-arm system can reach separate fruits concurrently [6]. In dense canopies, closely spaced fruits and surrounding branches can leave little room for a full-size robotic arm to maneuver [4]. Even when one arm can reach a fruit cluster, there may be insufficient clearance for a second full-size arm to reach a neighboring fruit at the same time. When the arms must take turns, the throughput gain from adding a second arm is limited [6]. This spatial constraint motivates the development of compact mini-arms designed to reach neighboring fruits concurrently from a shared gantry position.

## 1.1 Cartesian and Articulated Single-Arm Harvesters

A Cartesian arm with three degrees of freedom (DOF) positions its picking tool along three perpendicular axes. Each axis controls one coordinate, which simplifies positioning, while the tool mount fixes its orientation [5]. In field tests, the three-axis cotton harvester developed by Gharakhani et al. (2024) picked 55% of the reachable cotton bolls with an average cycle time of 8.8 seconds. The authors observed that the tool had difficulty collecting cotton from the far side of upward-facing bolls [7]. An articulated arm can vary both the position and orientation of its gripper, but the controller must coordinate several joint angles to achieve each desired pose [5]. Ren et al. (2024) developed a strawberry harvester using a single 6-DOF UR3e robotic arm. The arm detached each berry with a pulling and rotating motion. In trials at a commercial indoor farm, the system achieved 78% success on harvestable strawberries, with an average harvesting cycle time of 10.5 seconds [8]. Even when two ripe berries are within reach, a single gripper must still harvest them in sequence.

## 1.2 Delta Manipulators for Selective Harvesting

In a Delta manipulator, base-mounted motors drive three lightweight linkages that move a single picking tool at high speed [9]. As a result, Delta robots are well suited to repetitive tasks requiring fast translational motion and precise positioning. The base dimensions and link lengths determine how far the tool can reach [10]. Tituaña et al. (2024) developed a compact autonomous strawberry harvester whose Delta manipulator positioned a five-finger gripper from a fixed base with a radius of 225 mm. In trials on a commercial strawberry farm, the robot achieved an overall harvesting success rate of 71.7% and an average harvesting time of 7.5 s per fruit [11]. Using two such units to reach neighboring berries simultaneously would require mounting space for a second base and clearance for both sets of linkages to move without interfering.

## 1.3 Multi-Arm Harvesting Systems

The four-arm kiwifruit harvester developed by Williams et al. (2020) achieved a cycle time of 2.78 s per fruit in orchard trials [12]. Feng et al. (2023) compared single-arm and multi-arm operation on the same apple harvester. The system used four 3-DOF Cartesian arms and assigned each arm a region of the canopy. In orchard trials, the average picking time was 9.59 s per apple with one arm, 8.17 s with two, and 4.87 s with four [13]. The throughput gain depends on whether the arms have room to work simultaneously. Jiang et al. (2022) used two 6-DOF articulated arms to harvest grape bunches from a horizontal trellis. The arms could pick concurrently on opposite sides of the trellis. When both needed to enter the central zone, one waited until the other withdrew to avoid a collision [14]. This distinction matters in dense berry canopies, where two neighboring fruits may each be within reach of a full-size arm, yet the space around the cluster may accommodate only one arm at a time.

## 1.4 Field Motivation and Design of The Hybrid Mini-Arm Manipulator

The Harvest CROO strawberry harvester carries 16 independently operated picking units on a shared mobile platform [15]. Our design focused on the space around a single fruit cluster. During a preliminary field visit, we observed blueberries growing close together among stems and leaves. To explore how several arms might reach neighboring berries, we held a nonmotorized, 3D-printed model beside a cluster and positioned its mini-arms by hand. From one base position, individual arm tips could be directed toward different berries (Figure 1).

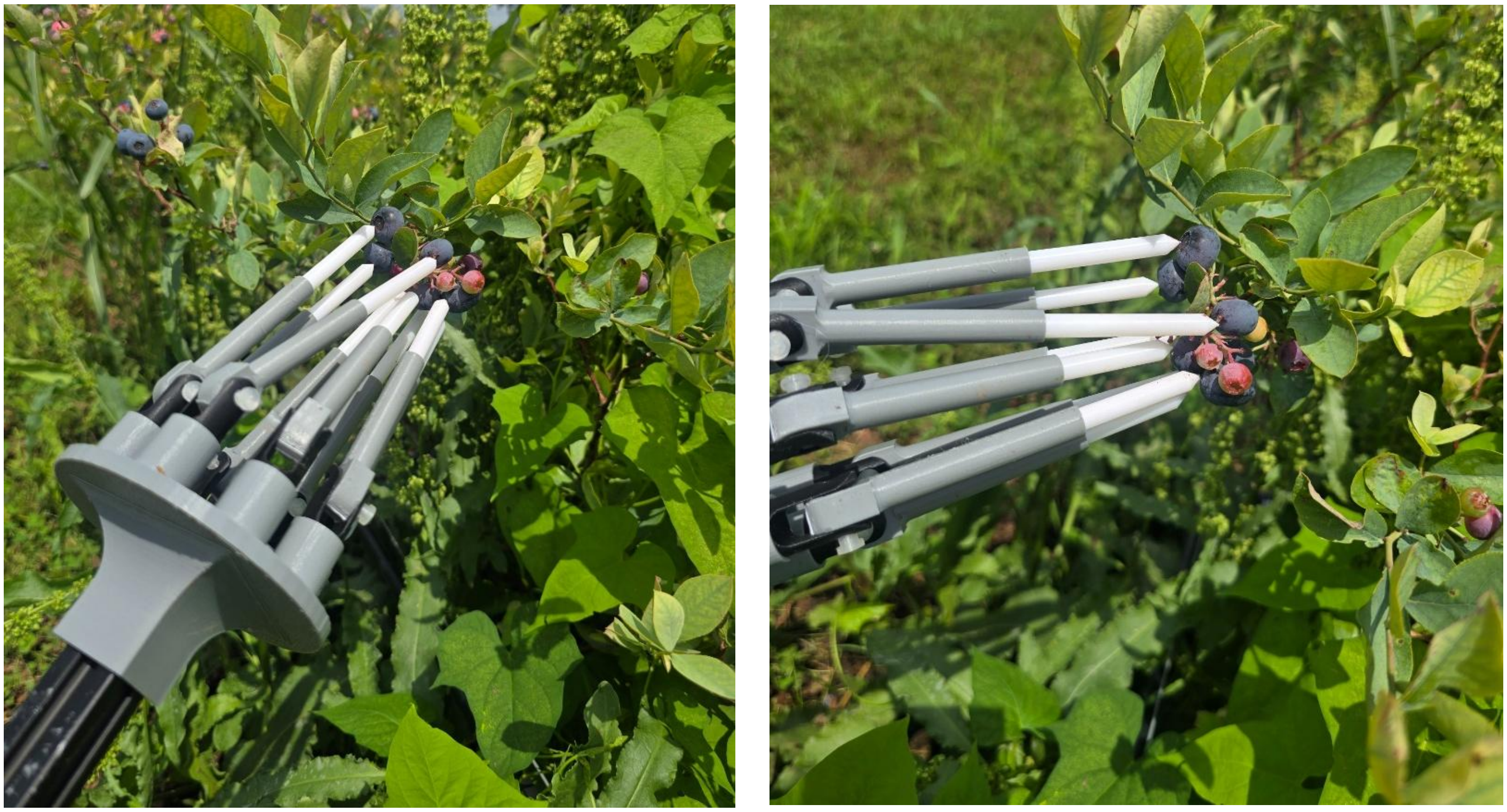

(a) (b)

*Figure 1: Nonmotorized, 3D-printed mini-arm model during the preliminary blueberry field visit. (a) Common base and mini-arms beside a blueberry cluster. (b) Close-up of the arm tips positioned by hand near individual berries.*

We designed and fabricated a motorized prototype with two mini-arms, the simplest configuration that allowed us to compare sequential and simultaneous reaching on the same hardware. The proposed system uses one shared 3-DOF Cartesian gantry for macro-positioning and two lightweight 3-DOF mini-arms for local manipulation. The gantry brings both arms within reach of a target pair. Each mini-arm then uses two revolute joints and one prismatic joint to orient and extend its tip toward its assigned target while the gantry remains stationary. We developed the inverse kinematics and motion control for this 9-DOF prototype and evaluated concurrent reaching on laboratory targets as a first step toward a system with additional mini-arms.

Table 1 summarizes the picking times reported for selected harvesting robots and shows how systems with multiple arms coordinate access to the crop.

*Table 1. Comparison of representative robotic manipulators developed for agricultural applications*

| No. | Reference | Arm Type | Arm Configuration and DOF | Application | Reported Performance | Main Advantage | Main Limitation / Remark |
|---|---|---|---|---|---|---|---|
| **1** | Gharakhani et al., cotton harvesting robot [7] | Single low-DOF Cartesian arm | 1 arm; 3-DOF Cartesian manipulator | Autonomous cotton harvesting | 55% of reachable cotton bolls harvested, with an average cycle time of 8.8 sec | Simple 3-DOF structure, low-cost control, closed-loop I-FMW algorithm | Sequential operation; one target at a time; limited throughput |
| **2** | Ren et al., strawberry harvester using UR3e [8]. | Single high-DOF articulated arm | 1 arm; 6-DOF UR3e | Strawberry harvesting in indoor farming | 78% success rate for harvestable strawberries, with an average harvesting cycle time of 10.5 s | Better dexterity in unstructured canopy | Handles one strawberry at a time; throughput remains limited |
| **3** | Tituaña et al., strawberry harvesting robot [11] | Single Delta parallel manipulator | 1 Delta manipulator; 3-DOF translational motion | Open-field strawberry harvesting | 71.7% harvesting success within three attempts per fruit, with an average of 7.5 s per picking attempt. | Fast manipulation; compact design | Performance decreased under occlusion, obstacles, and clustered fruit |
| **4** | Williams et al., kiwifruit harvester [12] | Multi-arm low-DOF harvester | 4 independent arms; 3 DOF per arm; total 12 DOF | Kiwifruit harvesting | 55.8% overall; 86.0% of reachable fruit; 2.78 sec/fruit | Parallel four-arm harvesting improves throughput | Larger system footprint; needs task scheduling and collision management |
| **5** | Keyi Zhu et al., dual-arm apple harvester [16] | Multi-arm low-DOF harvester | 2 arms; 4 DOF per arm; total 8 DOF | Apple harvesting in commercial orchards | 80.7% success for Gala; 79.7% success for Fuji; 5.97 sec per picking attempt; 28% time reduction compared to single-arm baseline | Strong hardware efficiency; pressure-feedback-based dual-arm coordination; shared vacuum system reduces power demand | Requires robust perception, suction control, and coordination in outdoor orchard conditions |
| **6** | Huang et al., dual-arm apple picker [17] | Dual-arm low-DOF harvester | Two 4-DOF arms (8 DOF for arm motion), each equipped with a 2-DOF mechanical gripper | Apple harvesting in orchard field trials | 76.97% success rate; 7.29 sec/fruit; 5.56% fruit damage rate | Vision-based 3D localization and genetic-algorithm task planning | More complex perception and coordination than single-arm systems |
| **7** | Feng et al., four-arm apple harvesting platform [13] | Multi-arm Cartesian harvesting system | 4 Cartesian arms; 3 DOF per arm; total 12 DOF | Apple harvesting | 4.87 s per fruit, approximately 1.96× speedup over single-arm operation, and 82.0% harvesting success for visible fruits | High collaborative picking efficiency | Larger hardware footprint and inter-arm coordination challenge |
| **8** | Zhang et al., automated white asparagus harvester [18] | Dual-arm low-DOF harvester | 2 parallel harvesting arms with independent work areas; 3 DOF per arm; total 6 DOF | White asparagus harvesting | Field trial: 82.6% asparagus recognition rate; 92.3% harvest success rate for recognized asparagus; 7.2% damage rate; dual arm saved 45.17% time compared to single arm | Specialized for selective below-soil cutting, with reduced collision risk due to separate working areas for each arm | Highly application-specific for selective white-asparagus harvesting; not a general-purpose manipulator for irregular 3D canopy harvesting |
| **9** | Jiang et al., grape harvesting platform [14] | Dual high-DOF articulated harvester | 2 Techsoft TB6-R5 arms; 6 DOF per arm; total 12 DOF | Horizontal-trellis grape harvesting | 86.7% recognition and harvesting success (13/15), averaging 8.76 s per successfully harvested bunch | High dexterity with collaborative dual-arm harvesting | Designed for standardized horizontal-trellis cultivation; mechanically complex |
| **10** | Sepúlveda et al., aubergine harvester [19] | Dual high-DOF articulated harvester | 2 Kinova MICO arms; 6 DOF per arm; total 12 DOF | Aubergine harvesting; leaf sweeping and peduncle cutting | 91.67% average harvesting success across three laboratory scenarios, with an average harvesting time of 26.2 s per fruit. | Can perform complex bimanual crop interaction | High cost, heavier structure, and complex control |
| **11** | Harvest CROO Strawberry Harvester [15] | Large-scale multi-arm harvesting system | 16 independent robotic manipulators; DOF not publicly specified | Open-field strawberry harvesting | 16 independently operating robotic picking units per harvester | High parallel harvesting capacity; modular and scalable architecture | Large and mechanically complex system with a potentially high capital cost |

The harvesters in Table 1 show that using multiple arms to work on separate targets can improve throughput. However, when fruit grows in clusters like the one shown in Figure 1, there may be insufficient space for multiple full-size arms to operate side by side. This constraint motivated the design of a compact system of mini-arms intended to reach neighboring fruit simultaneously in confined spaces while retaining the throughput advantage of parallel operation.

## 1.5 Study Objectives

The long-term goal is to mount several compact mini-arms on a shared gantry so they can reach neighboring fruit within a cluster at the same time. As a first step, we developed a prototype with two mini-arms, which provided the simplest configuration for studying how to position the gantry so that each arm could reach its assigned target. The specific objectives and main contributions of this work are summarized as follows:

1. Design and build a 9-DOF hybrid manipulator with two 3-DOF mini-arms mounted on a shared 3-DOF Cartesian gantry.

2. Model the manipulator using Denavit-Hartenberg parameters, derive its inverse kinematics, and develop a task planner that identifies pairs of targets the two mini-arms can reach from the same gantry position.

3. Integrate machine vision with motion control and evaluate the prototype in the laboratory. Measure arm-tip positioning error and compare the total time required to reach the same targets in single-arm and dual-arm operation.

Section 2 describes the materials and methods, including the system architecture, kinematic modeling, machine vision, task planning, and motion control. Section 3 presents the laboratory evaluation of the prototype. Section 4 discusses system performance and limitations, and Section 5 concludes the paper.

# 2 Methodology

## 2.1 System Architecture

The 9-DOF hybrid manipulator combines a shared 3-DOF Cartesian gantry (Figure 2a) with two independently actuated 3-DOF mini-arms mounted side by side on its Z-axis carriage (Figure 2b). The gantry moves both mini-arm bases together along the lateral (X), vertical (Y), and depth (Z) axes. Each mini-arm uses two revolute joints to orient its tip through roll and pitch and one prismatic joint to extend or retract the tip. Therefore, the complete system has 9 degrees of freedom: 3 DOF from the Cartesian gantry, 3 DOF from the left mini-arm, and 3 DOF from the right mini-arm.

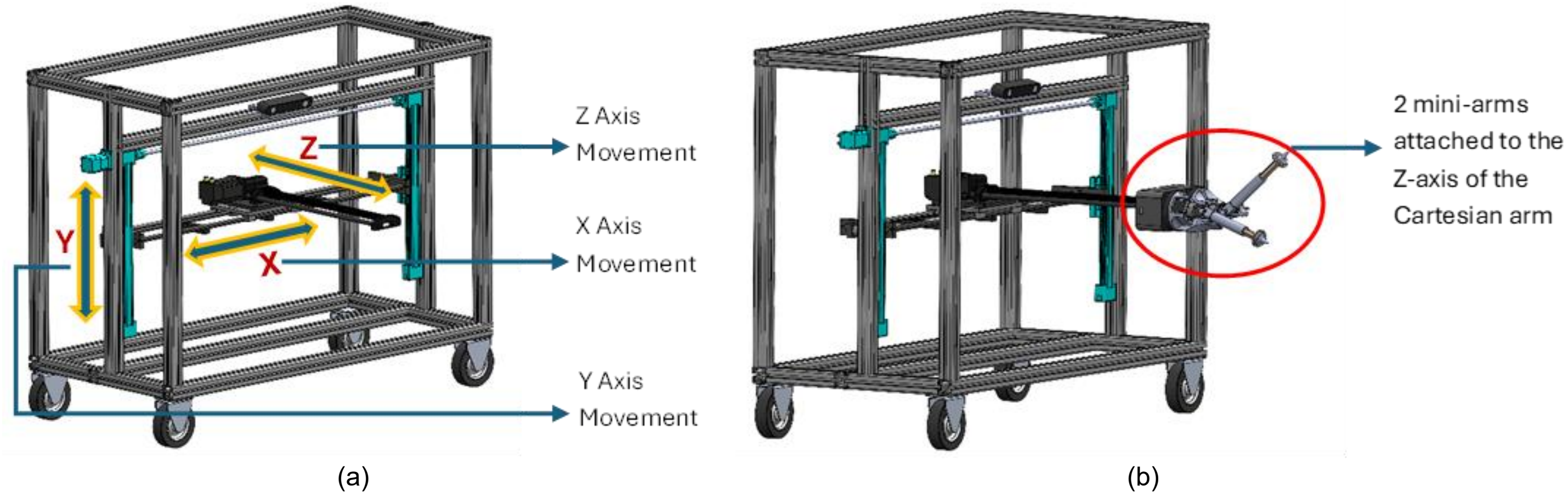

*Figure 2: SolidWorks model of the 9-DOF hybrid manipulator. (a) Cartesian gantry showing its three translation axes. (b) Assembled manipulator with both mini-arms mounted on the Z-axis carriage.*

For concurrent reaching, a single gantry position is selected from which both mini-arms can reach their assigned targets simultaneously. Each arm adjusts its own orientation and extension, allowing the two targets to lie at different depths.

## 2.2 Mini-Arm Design and Workspace

Each mini-arm needs to control both the direction of its tip and how far the tip reaches. For example, one arm may reach its assigned target while the other may point directly toward its target but still fall short of it. Moving the gantry closer would shift both arm bases, including the base of the arm already positioned for the other target. Adding more degrees of freedom may increase the flexibility, but it would also make the inverse kinematics, control logic, wiring, and mechanical structure more complex. On the other hand, using too few degrees of freedom would simplify the mechanism but severely limit its ability to reach targets located at different positions and depths. Therefore, each mini-arm was designed with two revolute joints and one telescopic prismatic joint. The revolute joints allow the arm to set the direction of the arm towards the target through roll and pitch movement. The prismatic joint then allows each mini-arm to adjust its reach independently. This 3-DOF RRP configuration provides sufficient local flexibility while maintaining a lightweight and compact mechanism. These characteristics were important because the proposed system aims to increase target-handling capability without requiring multiple full-size robotic arms. The modular architecture also allows the concept to be extended in future work by mounting additional mini-arms on the same shared Cartesian gantry.

Each mini-arm was modeled in SolidWorks, and its structural components were then fabricated using a 3D printer. Table 2 lists the nominal joint ranges for either mini-arm. In each kinematic chain, joints 1 to 3 belong to the three translational joints of the shared gantry, so the mini-arm joints are numbered 4 to 6. The revolute joint ($\theta_4$) provides roll motion, the second revolute joint ($\theta_5$) provides pitch motion, and the final prismatic joint ($d_6$) provides linear extension toward the target.

*Table 2: Nominal joint ranges of each mini-arm.*

| Joint variable | Motion | Range |
| --- | --- | --- |
| $\theta_4$ | Roll | −90° to +90° |
| $\theta_5$ | Pitch | −90° to +90° |
| $d_6$ | Telescopic extension | 0 mm to 76 mm |

Figure 3 shows how the mini-arm produces the three motions listed in Table 2. The first servo motor turns the pitch assembly about the roll axis (Figure 3a), and the second servo motor tilts the sleeve to set the pitch angle (Figure 3b). Together, these two joints set the direction in which the tip extends. The sleeve guides the sliding section along this direction as the tip extends or retracts (Figure 3c). To provide the telescopic extension mechanism within this compact assembly of the mini-arm, compression spring mechanism has been designed inside the sleeve which has been illustrated in Figure 4. The sliding section is connected to a geared stepper motor with a cable. When the motor winds the cable, it pulls the sliding section into the sleeve and compresses the spring, as shown in Figure 4(a). When the motor unwinds the cable, the spring expands and pushes the tip outward, as shown in Figure 4(b). Each mini-arm has its own extension mechanism, so the two arms can extend by different amounts to reach targets at different depths from the same gantry position.

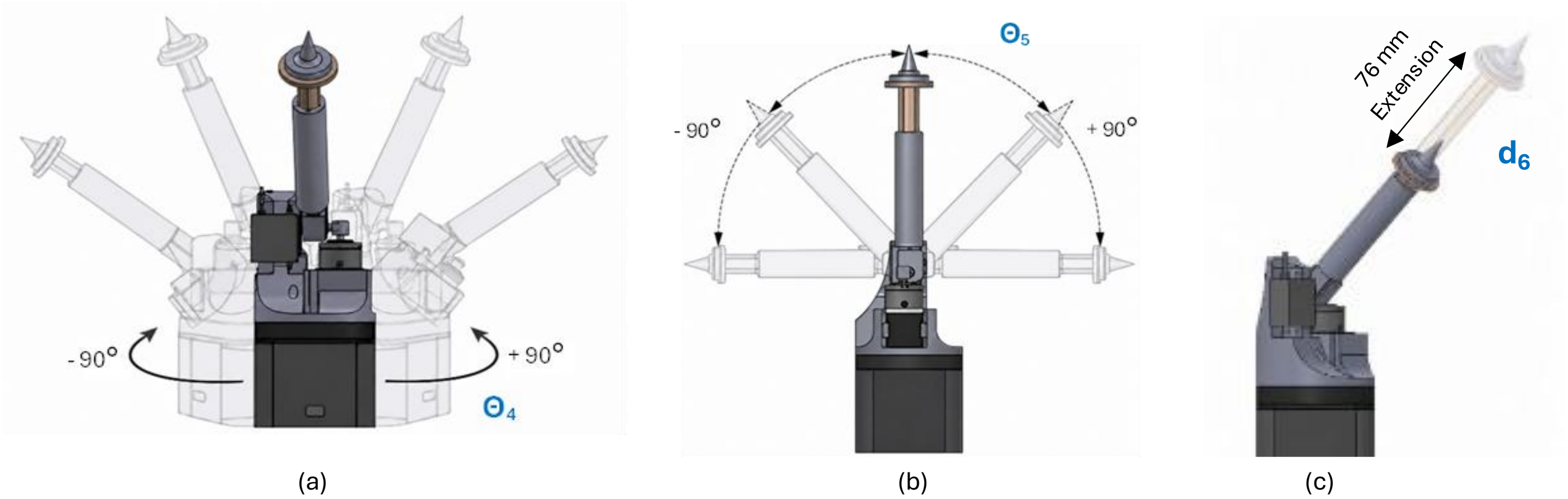

*Figure 3: CAD views of single 3-DOF RRP mini-arm showing (a) the roll joint ($\theta_4$) operating range from −90° to +90°, (b) the pitch joint ($\theta_5$) operating range from −90° to +90°, and (c) the prismatic joint ($d_6$) providing extension from 0 to 76 mm.*

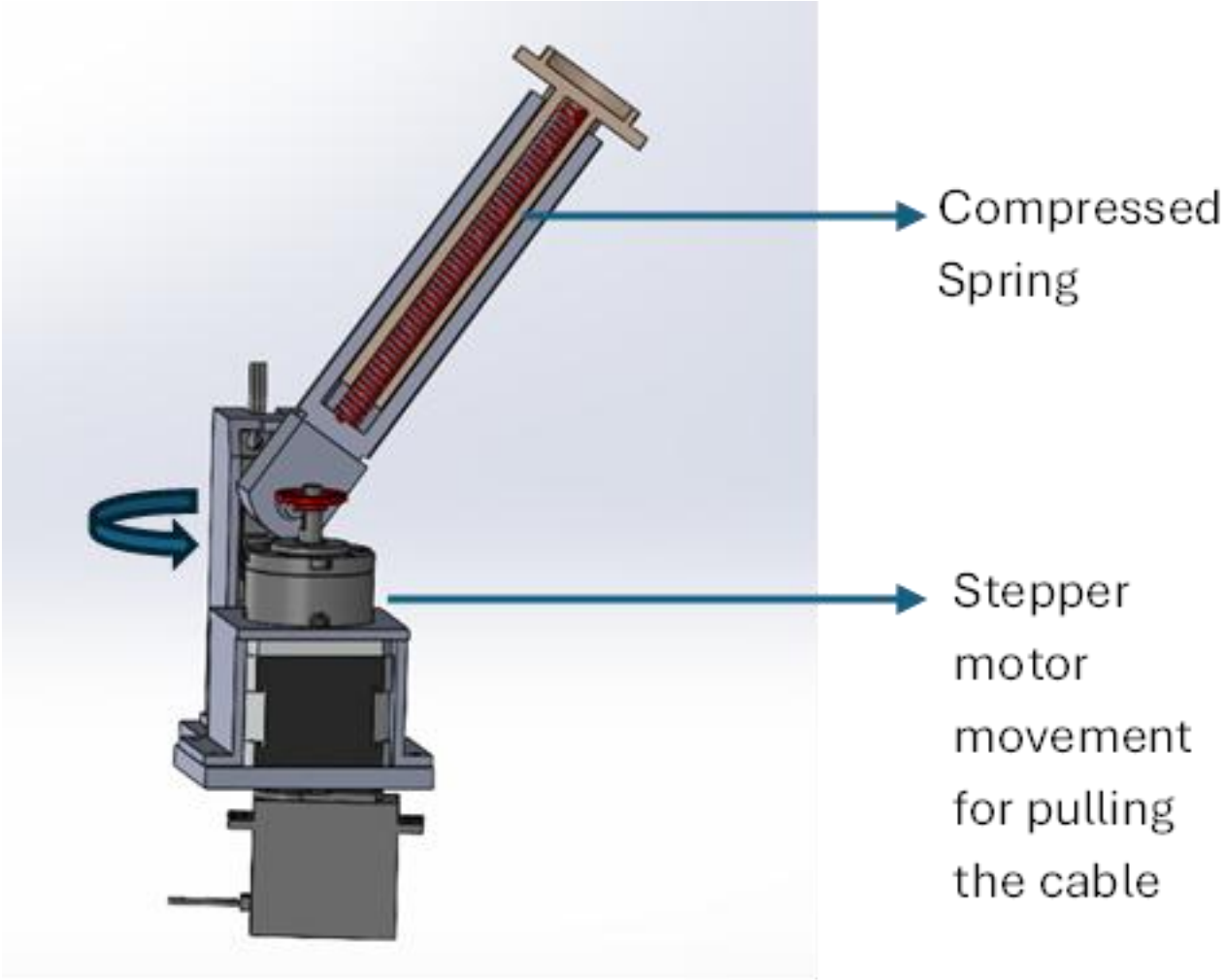

(a)

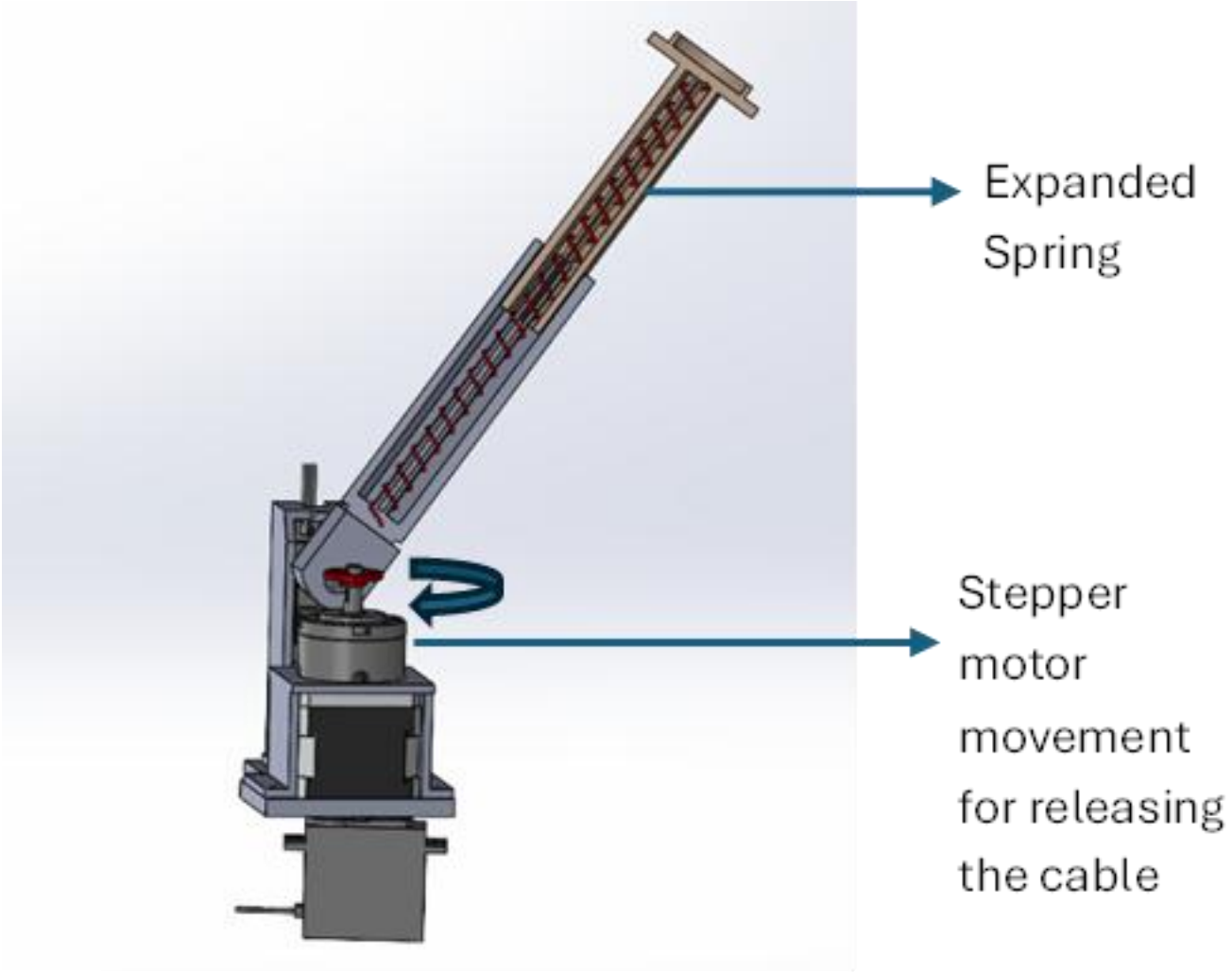

(b)

Figure 4: Illustration of the spring mechanism: *(a) stepper motor rotates to pull the cable and the spring compresses and the prismatic section retract, (b) stepper motor rotates in the opposite direction to release cable, and the spring expands to drive the prismatic section outward.*

Figure 5 shows how each joint contributes to the workspace of one mini-arm while the gantry is stationary. With the pitch angle fixed at 45° and the prismatic joint fully retracted, rotation of the roll joint moves the mini-arm tip along a circular arc around the roll axis (Figure 5a). Moving the pitch joint alone also moves the mini-arm tip through an arc in a single plane around the pitch axis (Figure 5b). When roll and pitch vary together, the mini-arm tip can reach into different directions across a spherical surface but all at the same distance from the shoulder (Figure 5d). Prismatic extension alone moves the mini-arm tip along a straight line in the direction the arm points (Figure 5c). When this prismatic extension is combined with roll and pitch movement, the spherical workspace expands into a hemispherical shell, allowing each mini-arm to reach targets at different distances from the shoulder in each direction (Figure 5e).

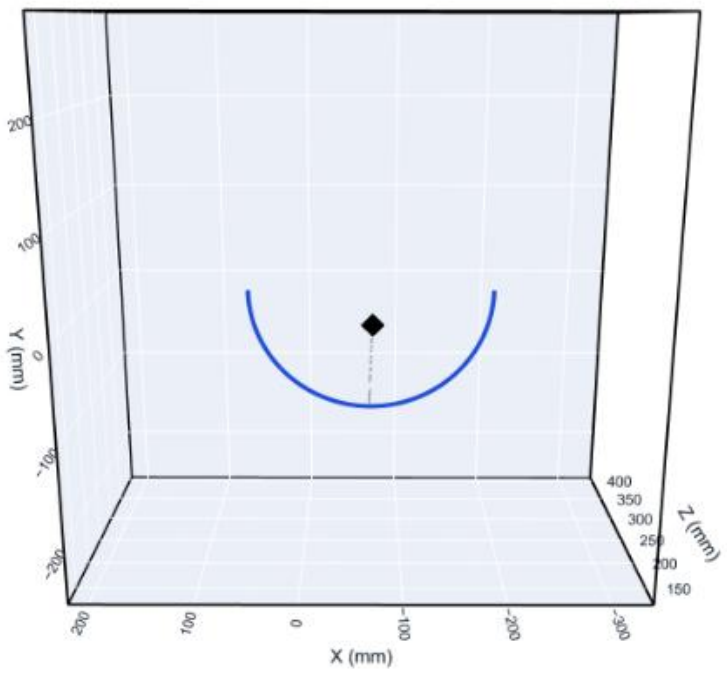

(a)

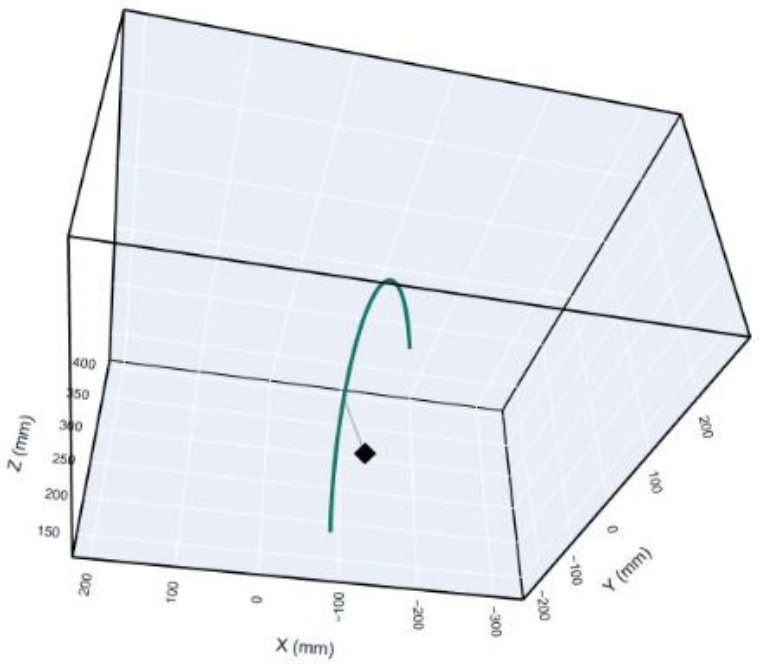

(b)

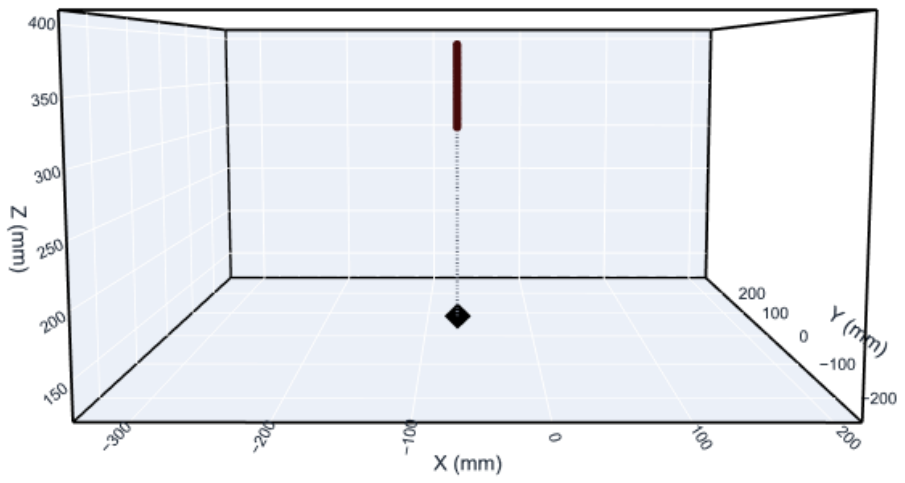

(c)

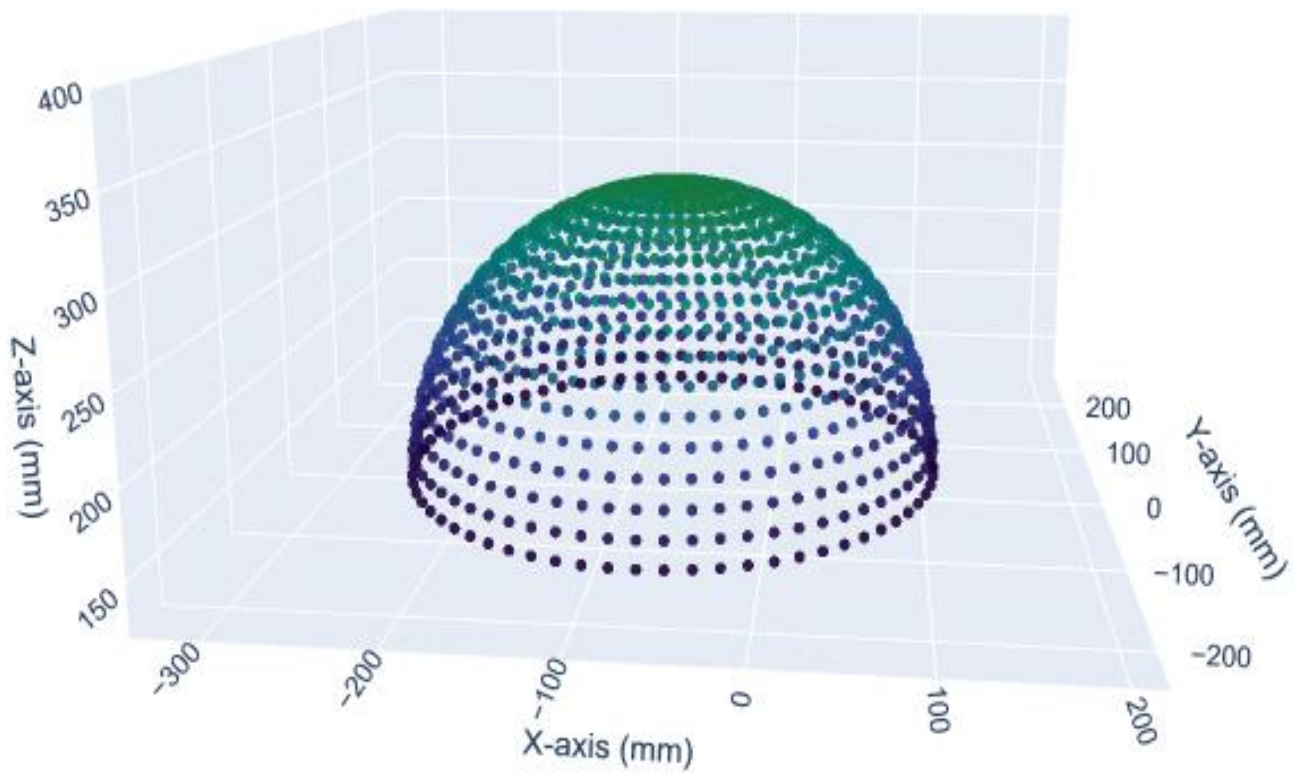

(d)

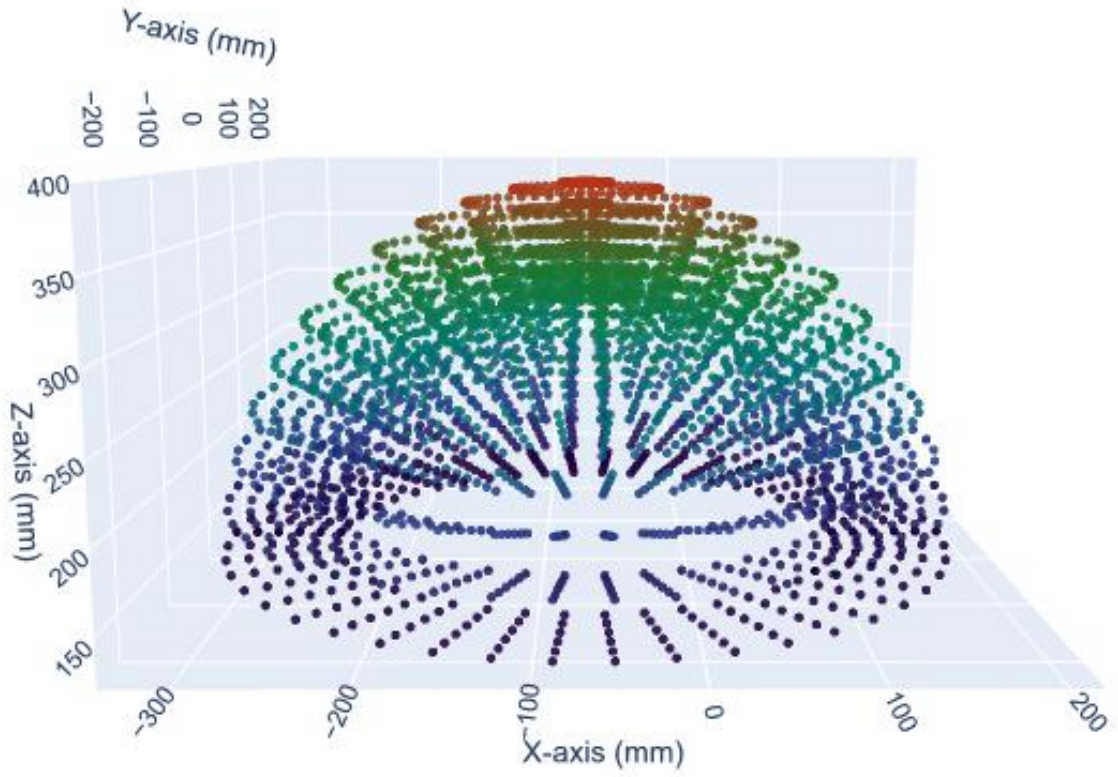

(e)

*Figure 5: Calculated tip workspace of one mini-arm with the gantry held stationary: (a) arc traced by roll movement, (b) arc traced by pitch movement, (c) Straight path of prismatic extension, (d) spherical surface swept by combined roll and pitch at a fixed extension, (e) expansion of the spherical workspace into a hemispherical shell by adding prismatic extension with roll and pitch movement, allowing the arm to reach different distances from the shoulder in each direction.*

## 2.3 Dual-Arm Assembly and Gantry Integration

Two mini-arms built to the design described in Section 2.2 were mounted side by side on a common support to form the dual-arm assembly. Figure 6(a) shows the SolidWorks model, and Figure 6(b) shows the fabricated dual mini-arm prototype. Each mini-arm has its own motors for roll, pitch, and extension, allowing the two tips to point in different directions and extend by different amounts. Figure 7 shows how the completed assembly was attached to the Z-axis carriage of the Cartesian gantry.

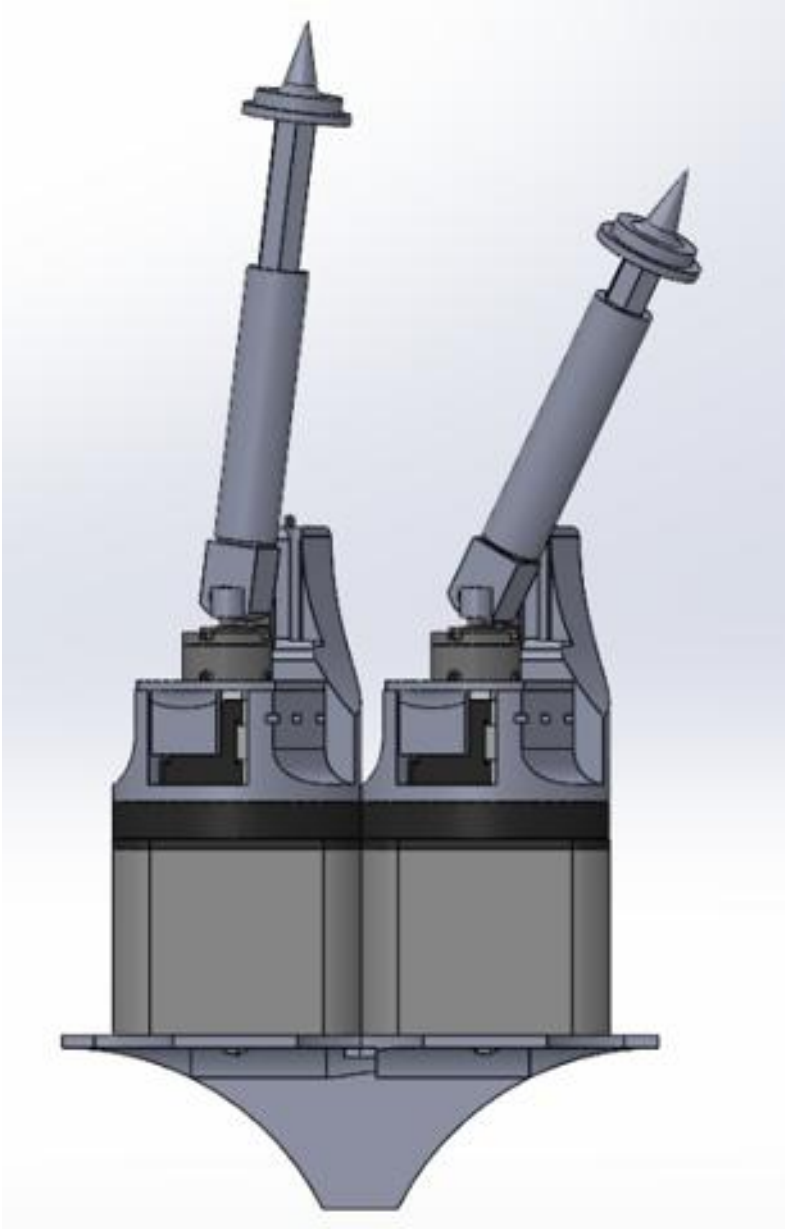

(a)

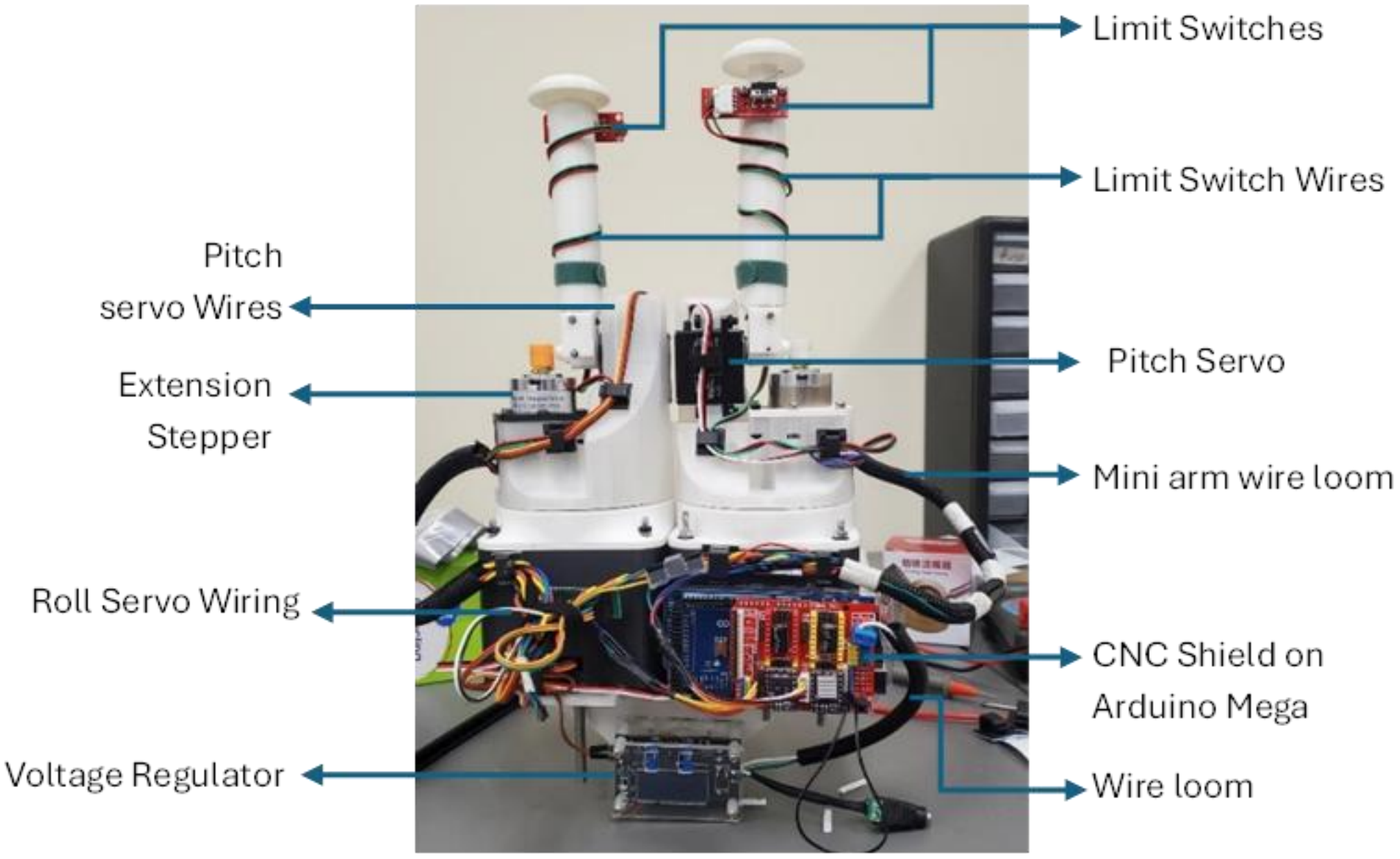

(b)

*Figure 6:Dual mini-arm assembly showing (a) the SolidWorks model and (b) the fabricated prototype with integrated wiring, motor drivers, and limit-switch connections.*

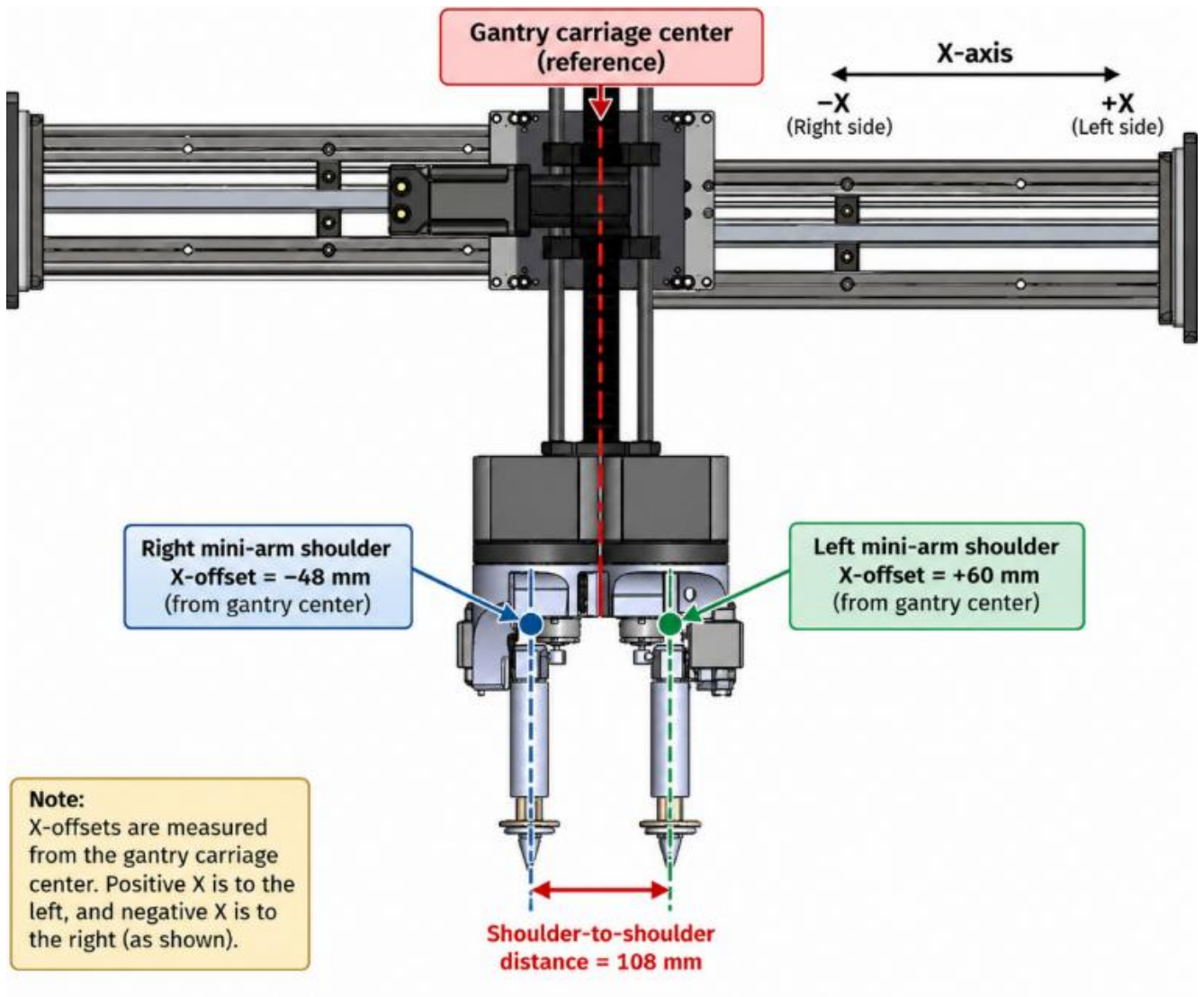

*Figure 7: Final mounting geometry of the dual mini-arm system showing the gantry carriage center, X-axis direction, and measured X-offsets of the left and right mini-arms.*

In the CAD model, the shoulders of the mini-arms were positioned symmetrically, 50 mm on either side of the carriage center. After mounting, the shoulder positions were measured along the X-axis relative to that center. The left shoulder was at +60 mm and the right shoulder was at -48 mm, giving a measured spacing of 108 mm. Figure 8(a) shows a three-dimensional cutaway of the overlapping hemispherical workspaces of the two mini-arms at a fixed gantry position. With the shoulders spaced 108 mm apart, the two arms together cover a wider region than either arm alone, while a target in the shared zone can be assigned to either arm. This shared zone covers approximately 125 $cm^2$, or 13.7% of the combined reachable area illustrated in Figure 8(b). The shared zone is shown in orange, while purple and green indicate the regions reachable only by the left and right arms, respectively. Figure 8(c) shows several berries growing close together among the leaves. In a cluster like this, the design goal is for the two mini-arms to approach different berries simultaneously from a shared gantry position. Because the arms can approach one another when reaching for separate targets, the control algorithm checks each proposed dual-arm configuration before sending a motion command. If the minimum distance between the two modeled arm segments is less than 44 mm, the command is blocked (Section 2.5.4).

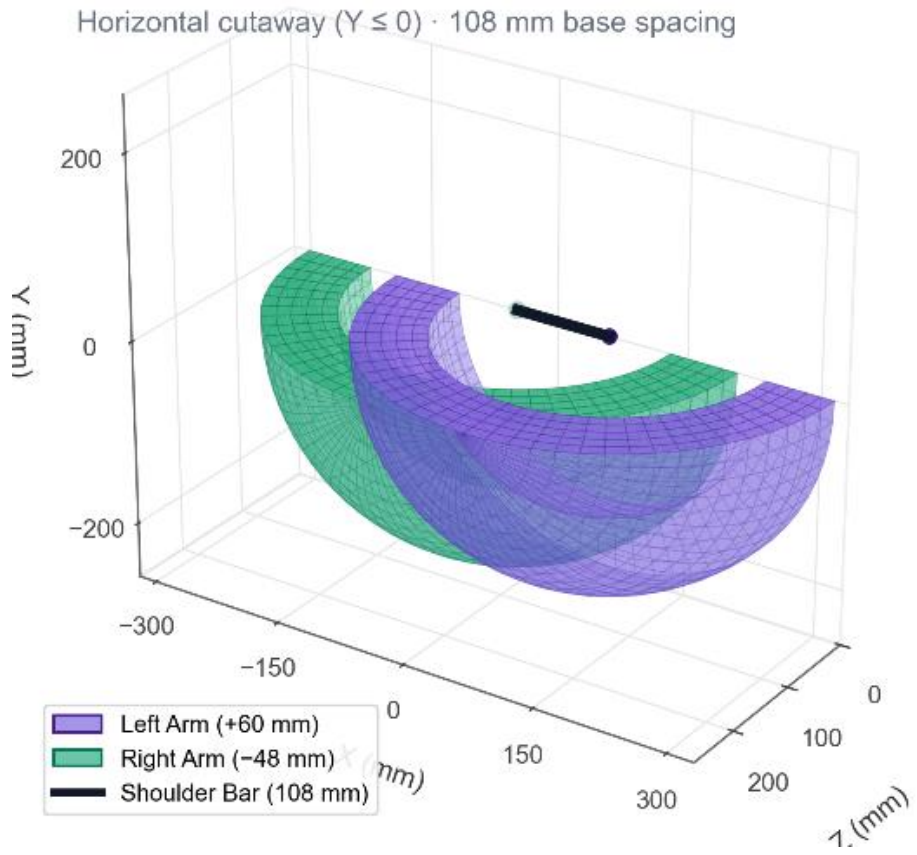

(a)

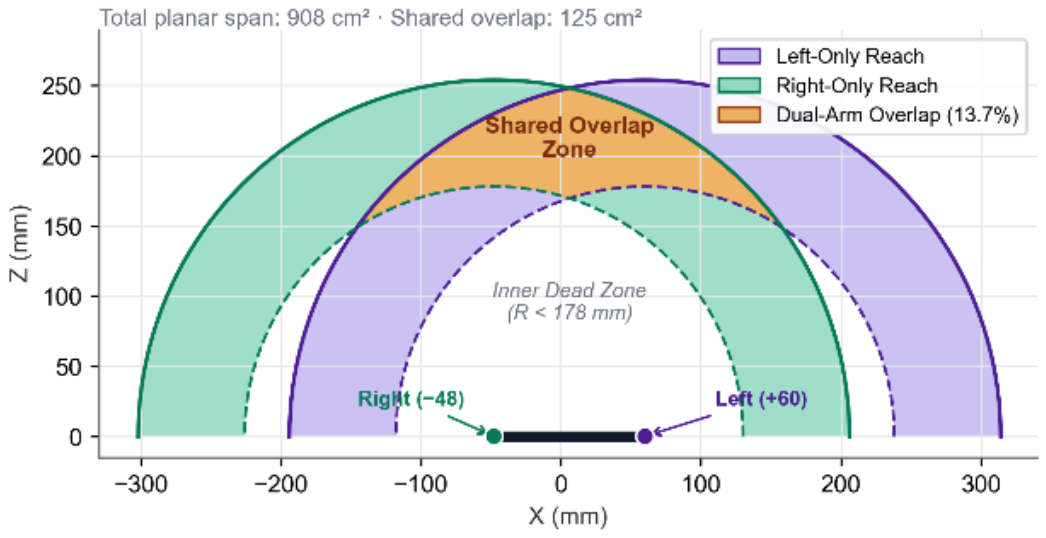

(b)

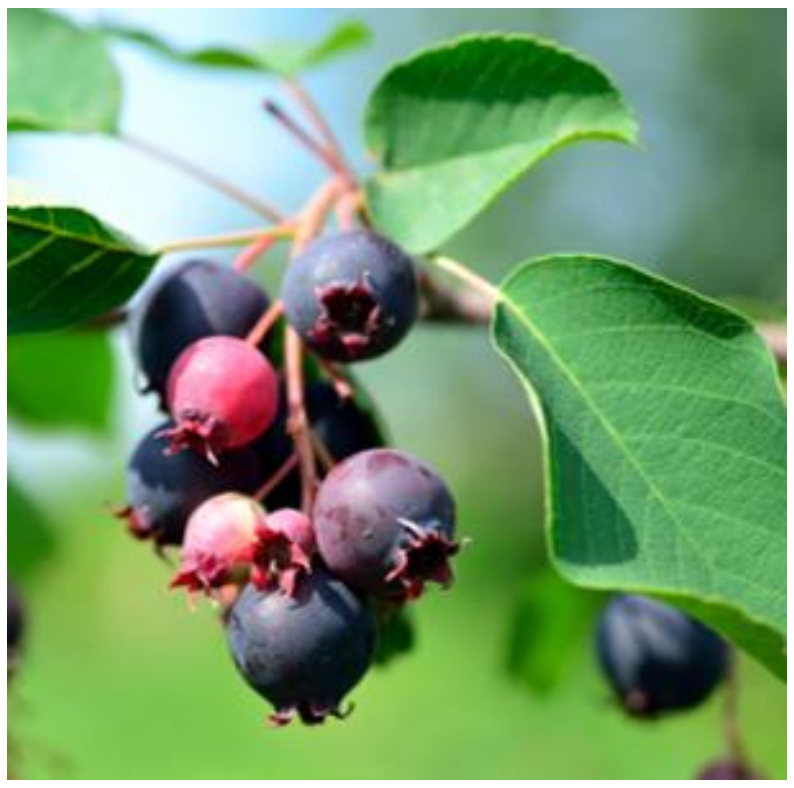

(c)

*Figure 8: Calculated tip workspaces of the two mini-arms at a fixed gantry position with 108 mm between the shoulders. (a) Three-dimensional cutaway of the two workspaces. (b) Horizontal cross-section showing positions reachable by the left arm only (purple), the right arm only (green), or either arm (orange). (c) Example of neighboring berries within a single fruit cluster.*

Figure 9(a) shows the complete 9-DOF prototype used for the laboratory reaching tests and Figure 9(b) provides the functional diagram of the prototype. A stereo camera mounted on the stationary gantry frame provided a fixed view of the targets. Using the positions of the detected targets, the control computer identified pairs that the two mini-arms could reach from the same gantry position. It then generated motion commands for the gantry and both mini-arms. Before sending the commands, the computer checked the proposed configuration for possible collisions between the mini-arms. Commands that passed this check were sent to the Arduino Mega, which controls the motors of the cartesian arm and the mini-arms. Section 2.4 describes how the targets were detected in the camera images and how their three-dimensional positions were transformed into the robot coordinate frame.

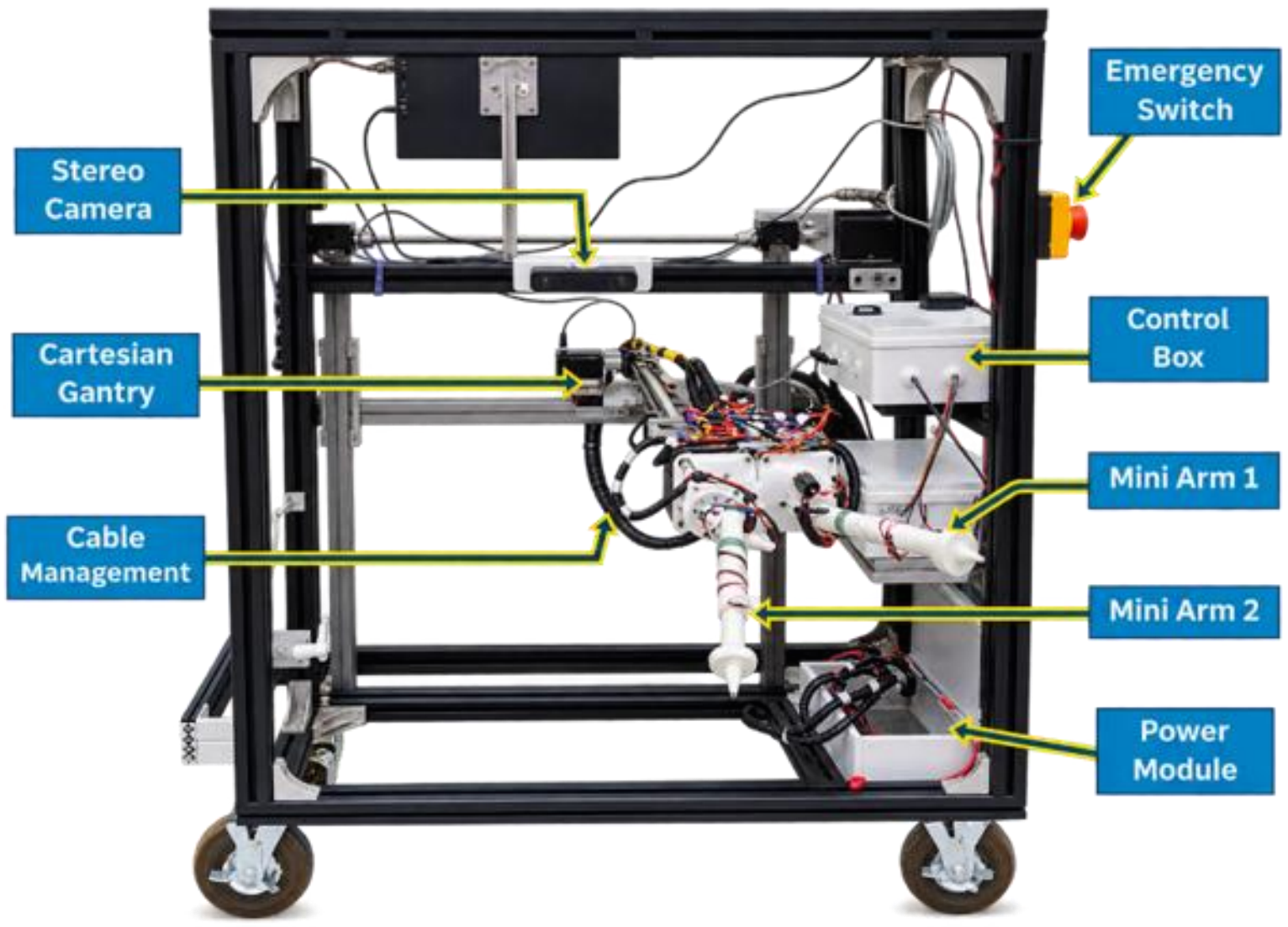

(a)

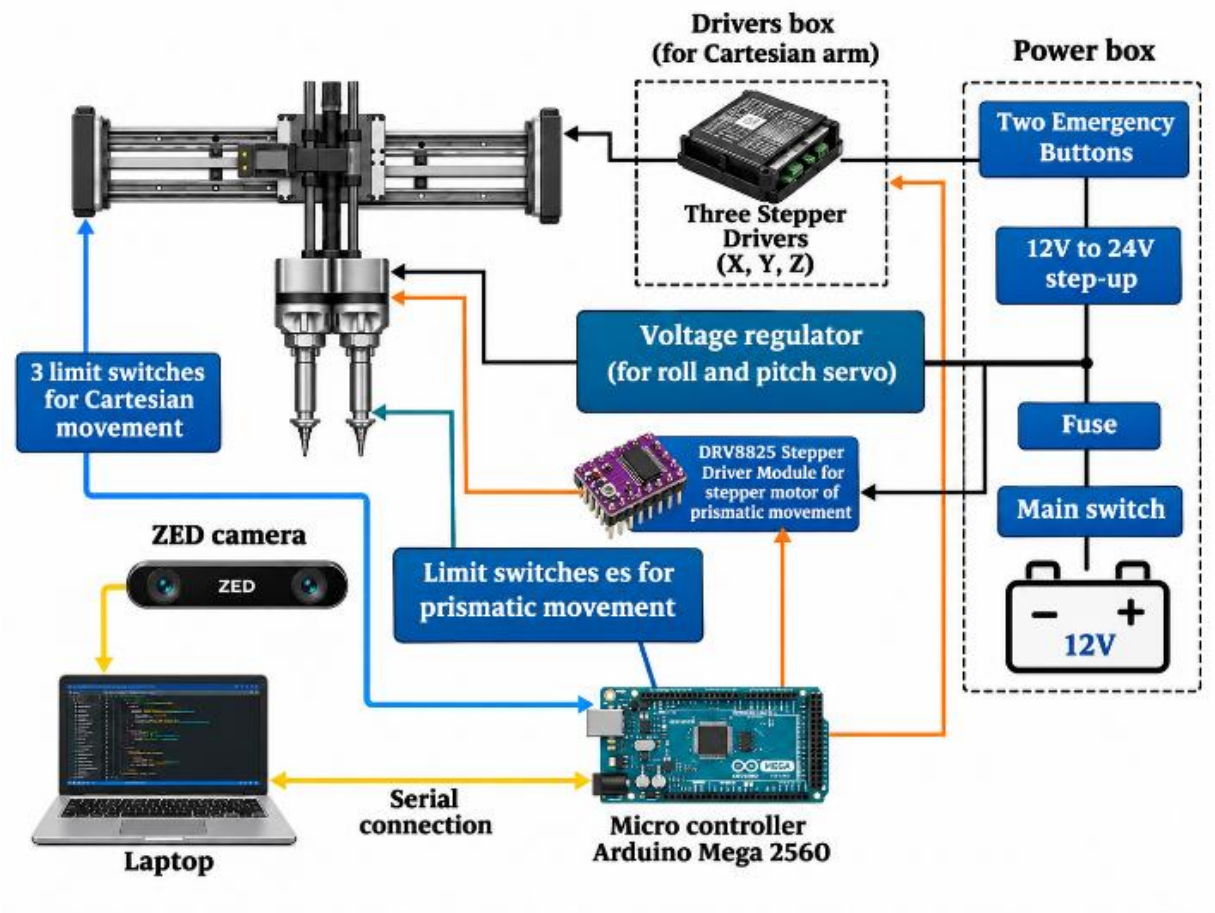

(b)

*Figure 9: (a) Final physical setup of the robotic system showing the dual mini-arm module mounted on the Cartesian gantry, together with the stereo camera, control box, power module, cable-management system, and emergency stop switch, (b) functional block diagram of the prototype robotic arm.*

## 2.4 Perception System and Coordinate Transformation

The ZED 2i stereo camera mounted on the fixed gantry frame (Figure 9 (a)) provided a stationary view of the laboratory targets. The camera operated at 1080p and 15 frames per second and provided both color images and depth data. A trained YOLO11n model located individual targets in the color images. For each accepted detection, depth measurements from within its bounding box were used to estimate the target’s three-dimensional position relative to the camera. These positions were then transformed into the robot base frame so the task planner could identify pairs of targets reachable from the same gantry position.

### 2.4.1 Laboratory Targets and Object Detection

Figure 10 shows the laboratory target station used for image collection. Each target was a 35 mm × 35 mm chipboard square with a laser-engraved 1 mm grid. The center of the grid marked the intended contact point for the mini-arm tip. The boards were attached to adjustable mounts on horizontal aluminum rails so that each target could be positioned independently in height, depth, and lateral position. Images were collected under different lighting conditions, with layouts ranging from a few widely spaced targets to dense groups like the one shown in Figure 10.

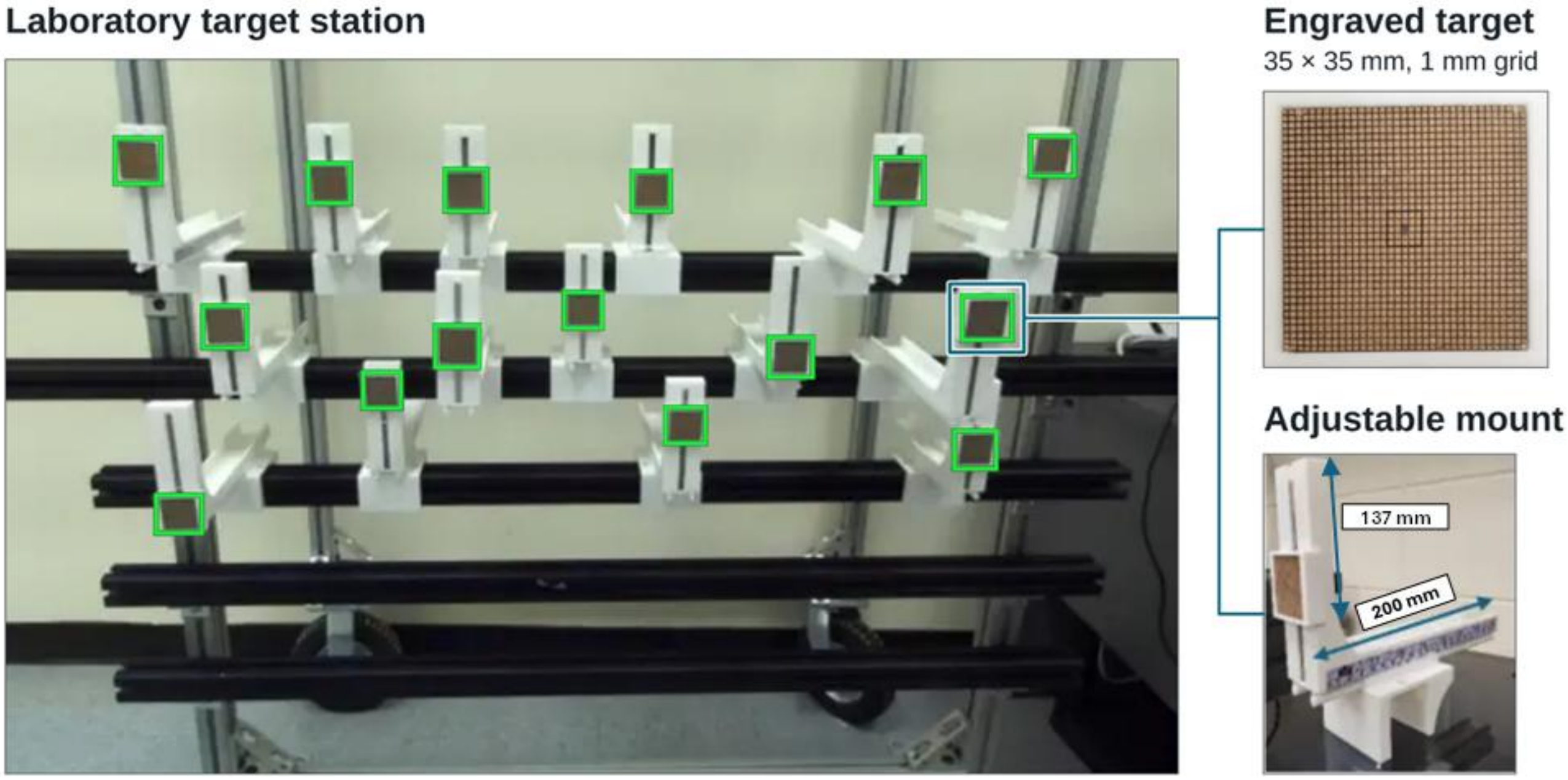

*Figure 10:Laboratory target station with a dense target arrangement. Green boxes mark manually annotated target locations. The blue callout shows one 35 mm × 35 mm chipboard target with its laser-engraved 1 mm grid and a side view of its adjustable mount and depth scale.*

Figure 11 shows how the images were prepared for training and how the trained detector was used on camera images. Across the 83 original images, 690 target instances were manually labeled with bounding boxes in Roboflow. Before augmentation, 25 images were set aside for testing. The remaining 58 were divided into 46 training images and 12 validation images. Only the training images were augmented using operations such as rotation and flipping. This increased the training set to 138 images and brought the total dataset to 175 images. A pretrained YOLO11n model was fine-tuned for 100 epochs using 640 × 640 pixel inputs and a batch size of 16. Five training runs used the same dataset split and training settings, with random seeds from 0 to 4. Each trained model was evaluated on the same 25 held-out images, which contained 243 labeled target instances. During prototype operation, the trained detector returned a bounding box for each target it identified in a ZED 2i color image. The center of each box was calculated in pixel coordinates $(u, v)$ and used to determine whether the detection fell within the region of interest for depth estimation, as described in Section 2.4.2.

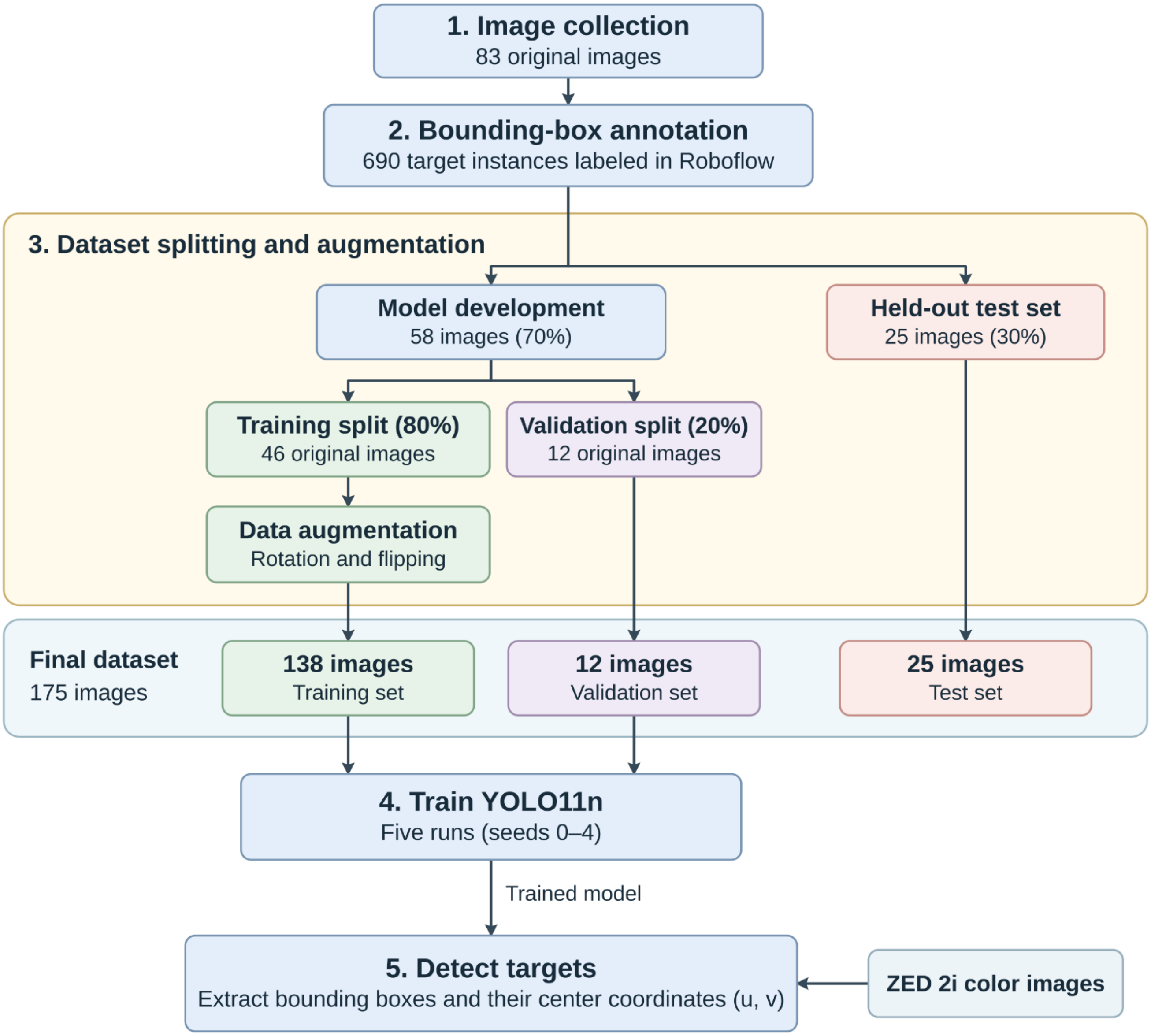

*Figure 11: Dataset preparation and YOLO11n training for detecting laboratory targets and extracting their bounding-box centers in ZED 2i color images.*

### 2.4.2 Depth-Based Target Localization

A rectangular region of interest (ROI) was defined in the 1920 × 1080 camera image to limit depth estimation to the area containing the target station. Equation (1) gives the pixel coordinates of the upper-left corner, $(x_1, y_1)$ and the lower-right corner, $(x_2, y_2)$. A detection was retained if its bounding-box center $(u, v)$ fell within this region and the box was at least 20 pixels wide and 20 pixels high.

$$ROI = (x_1, y_1, x_2, y_2) = (200,\ 300,\ 1680,\ 1050) \tag{1}$$

For each retained detection, stereo depth was sampled from the central 30% of the bounding box in both width and height. This kept the samples near the center of the engraved board and reduced the influence of the mount and background. Invalid measurements were discarded, and at least 100 valid depth samples were required to estimate the target position. To reduce the influence of depth outliers, samples were retained if their depth differed from the median depth by no more than 20 mm or 2% of the median depth, whichever was greater. The median of each coordinate was then calculated to estimate the three-dimensional target position $(X_c, Y_c, Z_c)$ in millimeters relative to the camera. If fewer than 25 samples remained after outlier rejection, the median coordinates of all initially valid samples were used. The tracking ID linked measurements of the same target across successive frames. To reduce frame-to-frame variation in the estimated target position, an exponential smoothing filter was applied to each of the three camera-frame coordinates, as shown in Equation (2).

$$\boldsymbol{P}_{smooth}^{t} = \alpha \, \boldsymbol{P}_{raw}^{t} + (1 - \alpha) \, \boldsymbol{P}_{smooth}^{t-1}, \qquad \alpha = 0.40 \tag{2}$$

In Equation (2), the current measurement at frame $t$ contributed 40% to the updated position, and the previous smoothed position contributed 60%. For each new tracking ID, the first valid measurement initialized the filter. The resulting camera-frame positions were then transformed into the robot base frame as described in Section 2.4.3.

### 2.4.3 Camera-to-Robot Coordinate Transformation

After temporal smoothing, the position of each target was known relative to the ZED 2i camera. To determine whether the mini-arms could reach a target, its position was expressed relative to the base of the Cartesian gantry. Figure 12 shows how the camera was mounted on the gantry frame. The camera and robot X-axes pointed in opposite directions, and the camera was tilted 14° downward. Because of this tilt, both the vertical and depth measurements from the camera contributed to the target’s height and depth in the robot frame.

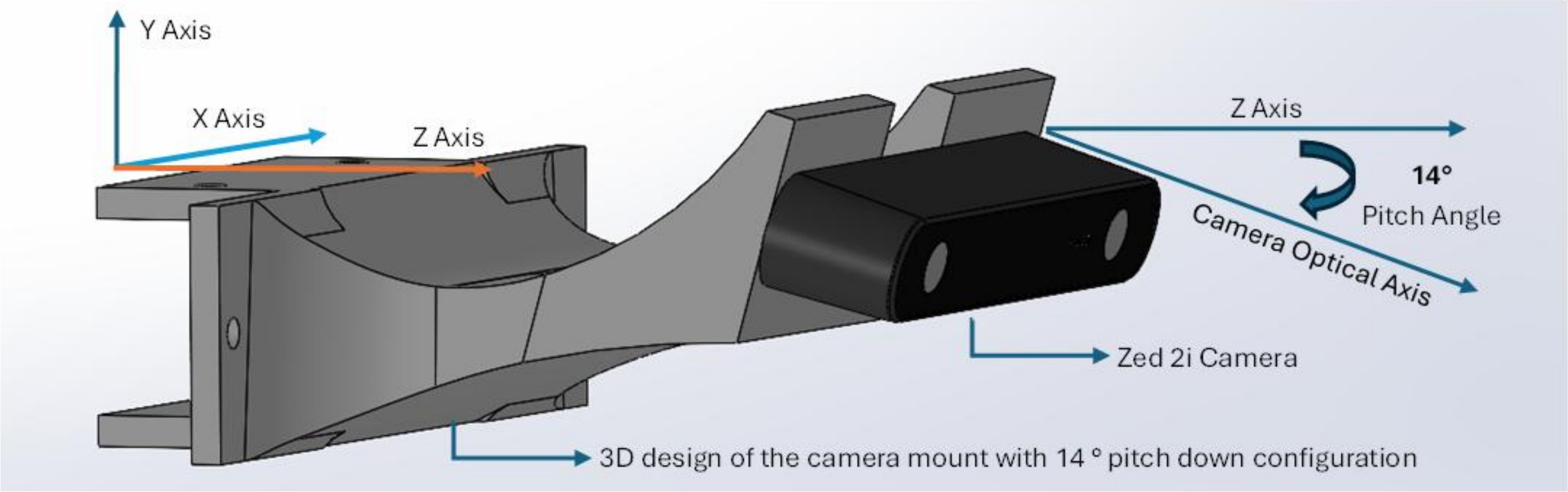

*Figure 12: 3D design of the ZED 2i camera mount showing the eye-to-hand configuration, coordinate-axis orientation, and 14° downward pitch of the camera optical axis.*

Figure 13 shows how the camera and robot coordinates were paired for calibration. A target was placed at several locations within the workspace. At each location, the camera measured the position of the target center. The gantry was then aligned with the same center, and the corresponding robot coordinates were read from the Arduino controller. These paired measurements were used to determine the transformation from the camera frame $C$ to the robot base frame $B$.

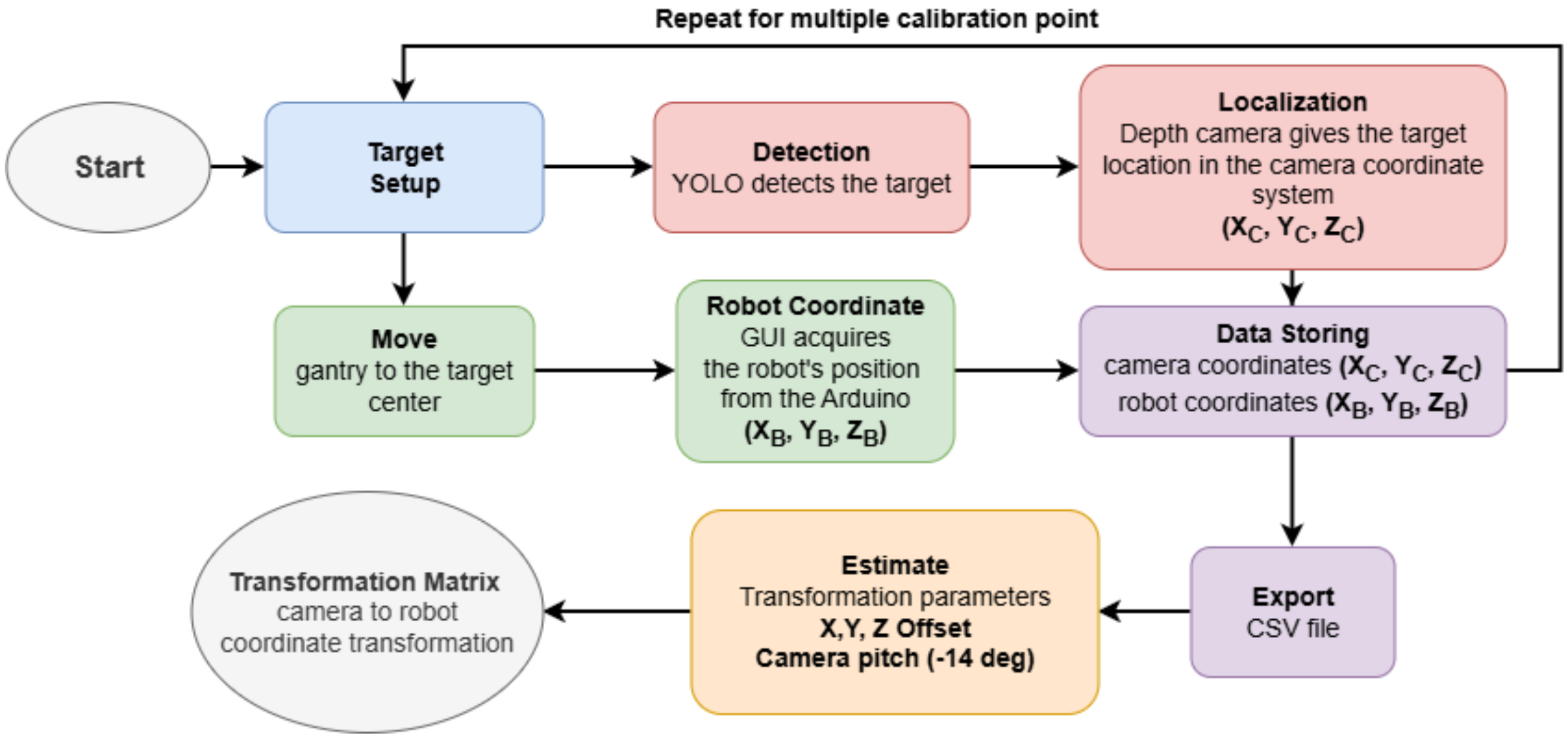

*Figure 13: Camera-to-robot calibration workflow showing target placement, camera-coordinate measurement, robot-base-coordinate acquisition, paired-data collection, CSV export, and estimation of the camera-to-robot transformation parameters.*

For target $i$, the camera-frame position is $\mathbf{p}_{C,i} = \left[X_{C,i}, Y_{C,i}, Z_{C,i}\right]^T$, where $X_{C,i}$, $Y_{C,i}$, and $Z_{C,i}$ represent the target coordinates measured in millimeters along the camera coordinate axes (Equation (3a)). The robot-frame position for the same target is $\mathbf{p}_{B,i} = \left[X_{B,i}, Y_{B,i}, Z_{B,i}\right]^T$, where $X_{B,i}$, $Y_{B,i}$, and $Z_{B,i}$ represent the target coordinates measured in millimeters along the robot base coordinate axes. Camera-frame position $\mathbf{p}_{C,i}$ and robot-frame position $\mathbf{p}_{B,i}$ are related by Equation (3b).

$$\mathbf{p}_{C,i} = \begin{bmatrix} X_{C,i} \\ Y_{C,i} \\ Z_{C,i} \end{bmatrix}, \quad \mathbf{p}_{B,i} = \begin{bmatrix} X_{B,i} \\ Y_{B,i} \\ Z_{B,i} \end{bmatrix} \tag{3a}$$

$$\begin{aligned}
\begin{bmatrix} \mathbf{p}_{B,i} \\ 1 \end{bmatrix} = \begin{bmatrix} X_{B,i} \\ Y_{B,i} \\ Z_{B,i} \\ 1 \end{bmatrix} = \mathbf{T}_{C \to B} \begin{bmatrix} X_{C,i} \\ Y_{C,i} \\ Z_{C,i} \\ 1 \end{bmatrix} &= \begin{bmatrix} -1 & 0 & 0 & x\ offset \\ 0 & -cos\,\theta & sin\,\theta & y\ offset \\ 0 & sin\,\theta & cos\,\theta & z\ offset \\ 0 & 0 & 0 & 1 \end{bmatrix} \begin{bmatrix} X_{C,i} \\ Y_{C,i} \\ Z_{C,i} \\ 1 \end{bmatrix} \\
&= \begin{bmatrix} -1 & 0 & 0 & 381 \\ 0 & -cos(-14°) & sin(-14°) & 693.6 \\ 0 & sin(-14°) & cos(-14°) & -156 \\ 0 & 0 & 0 & 1 \end{bmatrix} \begin{bmatrix} X_{C,i} \\ Y_{C,i} \\ Z_{C,i} \\ 1 \end{bmatrix}
\end{aligned} \tag{3b}$$

Here, $\mathbf{T}_{C \to B}$ is the homogeneous transformation matrix from the camera frame $C$ to the robot base frame $B$. The terms 381 mm, 693.6 mm, and −156 mm represent the calibrated translational offsets between the two frames, while $\theta = -14^\circ$ represents the downward camera pitch angle. The index $i$ identifies an individual detected target.

Therefore, the final simplified camera-to-robot-base transformation is:

$$X_{B,i} = 381 - X_{c,i} \tag{4a}$$

$$Y_{B,i} = 693.6 - Y_{c,i}\cos\theta + Z_{c,i}\sin\theta \tag{4b}$$

$$Z_{B,i} = -156 + Y_{c,i}\sin\theta + Z_{c,i}\cos\theta \tag{4c}$$

The task planner used a world coordinate frame that accounted for the 156 mm longitudinal offset between the gantry carriage and the mini-arm shoulders. The X- and Y-coordinates remained unchanged, while the depth coordinate was adjusted according to Equation (4d).

$$X_{w,i} = X_{B,i}, \qquad Y_{w,i} = Y_{B,i}, \qquad Z_{w,i} = Z_{B,i} + 156 \tag{4d}$$

The resulting world coordinates were supplied to the task planner to evaluate target reachability, identify feasible target pairs, and determine the required gantry positions and mini-arm joint movements, as described in Section 2.5.

## 2.5 Inverse Kinematics and Basic Control Strategy

The world coordinates obtained in Section 2.4 were used to determine the gantry position and mini-arm joint movements required to reach the detected targets. Since both mini-arms share the same Cartesian gantry, moving the gantry changes the positions of both shoulders simultaneously. A gantry position that brings one target within reach of its assigned mini-arm may place the other target beyond the reach of the second mini-arm. Therefore, for each candidate target pair, the planner first determined a common gantry position from which both mini-arms could reach their assigned targets. The world coordinates of the targets assigned to the left and right mini-arms were represented by $\mathbf{p}_L$ and $\mathbf{p}_R$, respectively, and combined into the six-coordinate vector $\mathbf{P}$, as shown in Equations (5a) and (5b).

$$\mathbf{p}_L = \begin{bmatrix} X_L \\ Y_L \\ Z_L \end{bmatrix}, \qquad \mathbf{p}_R = \begin{bmatrix} X_R \\ Y_R \\ Z_R \end{bmatrix} \tag{5a}$$

$$\mathbf{P} = \begin{bmatrix} \mathbf{p}_L \\ \mathbf{p}_R \end{bmatrix} = \begin{bmatrix} X_L \\ Y_L \\ Z_L \\ X_R \\ Y_R \\ Z_R \end{bmatrix} \in \mathbb{R}^6 \tag{5b}$$

The complete configuration of the 9-DOF manipulator was represented by the joint vector $\mathbf{q}$ in Equation (6a). The first three variables represent the shared Cartesian gantry carriage position, followed by the roll, pitch, and prismatic extension of the left and right mini-arms, respectively. For each accepted target pair, the planner determined a feasible configuration $\mathbf{q}^*$ using the mapping $\mathcal{K}$ in Equation (6b), which incorporates shared gantry positioning and the inverse kinematics of both mini-arms.

$$\mathbf{q} = \begin{bmatrix} X_g & Y_g & Z_g & \theta_{4L} & \theta_{5L} & d_{6L} & \theta_{4R} & \theta_{5R} & d_{6R} \end{bmatrix}^T \in \mathbb{R}^9 \tag{6a}$$

$$\mathbf{q}^* = \mathcal{K}(\mathbf{P}) \tag{6b}$$

The forward kinematics of the left and right mini-arms are represented by the functions $\mathbf{F}_L$ and $\mathbf{F}_R$ in Equations (7a) and (7b). Both functions share the same three gantry coordinates, while the remaining joint variables are specific to each mini-arm. The two target positions specify six coordinates for nine joint variables, allowing multiple feasible configurations for some target pairs. Selecting a common gantry position reduces the remaining problem to determining the three joint variables of each mini-arm independently.

$$\boldsymbol{p}_L = \boldsymbol{F}_L(X_g, Y_g, Z_g, \theta_{4L}, \theta_{5L}, d_{6L}) \tag{7a}$$

$$\boldsymbol{p}_R = \boldsymbol{F}_R(X_g, Y_g, Z_g, \theta_{4R}, \theta_{5R}, d_{6R}) \tag{7b}$$

### 2.5.1 Inverse Kinematics via DH Parameters & Custom Kinematics Calculator

Each mini-arm was modeled as a six-joint kinematic chain comprising the three translational joints of the shared Cartesian gantry and the three joints of the corresponding mini-arm. Table 3 presents the Denavit-Hartenberg (DH) parameters used to describe each chain. According to the assigned coordinate frames, the gantry carriage positions are given by $X_g = d_3$, $Y_g = d_2$, and $Z_g = d_1$. The mini-arm shoulders are located 156 mm ahead of the carriage along the Z-axis, giving a common shoulder depth of $Z_s = Z_g + 156$mm. The lateral shoulder offset, $b_i$, is +60 mm for the left mini-arm and −48 mm for the right mini-arm, as measured in Section 2.3.

*Table 3: Denavit-Hartenberg parameters of each six-joint kinematic chain of the hybrid manipulator.*

| Link | $d_n$ (mm) | $\theta_n$ | $a_n$ (mm) | $\alpha_n$ |
| --- | --- | --- | --- | --- |
| **1** | $d_1 + 156$ | 0° | 0 | 270° |
| **2** | $d_2$ | 90° | 0 | 90° |
| **3** | $d_3 + b_i$ | 90° | 0 | 270° |
| **4** | 0 | $\theta_4$ | 0 | 90° |
| **5** | 0 | $\theta_5 + 180°$ | 0 | 90° |
| **6** | $d_6 + 178$ | 0° | 0 | 0° |

*Note: $b_L = +60$ mm and $b_R = -48$ mm represent the measured lateral shoulder offsets.*

Equation (8) gives the homogeneous transformation matrix between two consecutive coordinate frames. The parameters $d_n$ and $\theta_n$ describe translation along and rotation about the preceding Z-axis, respectively, while $a_n$ and $\alpha_n$ describe translation along and rotation about the new X-axis. The complete transformation from the world frame to each mini-arm tip combines the shared gantry motion, the shoulder mounting offset, and the local mini-arm motion, as expressed in Equations (9a) - (9c).

$${}^{n-1}\mathbf{T}_n = \begin{bmatrix} \cos\theta_n & -\sin\theta_n \cos\alpha_n & \sin\theta_n \sin\alpha_n & a_n \cos\theta_n \\ \sin\theta_n & \cos\theta_n \cos\alpha_n & -\cos\theta_n \sin\alpha_n & a_n \sin\theta_n \\ 0 & \sin\alpha_n & \cos\alpha_n & d_n \\ 0 & 0 & 0 & 1 \end{bmatrix} \tag{8}$$

$$T_{base_to_tip} = T_{gantry} \times T_{offset} \times T_{mini_arm} \tag{9a}$$

$$T_{base_to_left_tip} = T_{gantry} \times T_{left_offset} \times T_{left_mini_arm} \tag{9b}$$

$$T_{base_to_right_tip} = T_{gantry} \times T_{right_offset} \times T_{right_mini_arm} \tag{9c}$$

Multiplying the six transformation matrices gives the position of the mini-arm tip in the world coordinate frame. The distance from the shoulder to the tip is determined by the fixed dimensions of the mini-arm and its prismatic extension. With the arm fully retracted, the 134 mm sleeve and 44 mm cone provide a shoulder-to-tip distance of 178 mm. The prismatic joint adds up to 76 mm of extension, giving a radial reach of 178-254 mm. The resulting tip coordinates are expressed in Equations (10a) - (10c).

$$p_x = d_3 + b_i + (178 + d_6)\sin\theta_4 \sin\theta_5 \tag{10a}$$

$$p_y = d_2 - (178 + d_6)\cos\theta_4 \sin\theta_5 \tag{10b}$$

$$p_z = 156 + d_1 + (178 + d_6)\cos\theta_5 \tag{10c}$$

For inverse kinematics, the target coordinates and the selected gantry position are known. Subtracting the shoulder coordinates from the target coordinates gives the local target vector $\mathbf{K}$, as shown in Equation (11). The magnitude of this vector gives the required shoulder-to-target distance, $r$. Subtracting the fully retracted arm length from this distance determines the required prismatic extension, as expressed in Equations (12a) and (12b).

$$\mathbf{K} = \begin{bmatrix} K_x \\ K_y \\ K_z \end{bmatrix} = \begin{bmatrix} p_x - d_3 - b_i \\ p_y - d_2 \\ p_z - 156 - d_1 \end{bmatrix} \tag{11}$$

$$r = \sqrt{K_x^2 + K_y^2 + K_z^2} \tag{12a}$$

$$d_6 = r - 178 \tag{12b}$$

The direction of the local target vector determines the required roll and pitch angles. Equations (13a) and (13b) give the first angular solution using the two-argument arctangent function to identify the appropriate angular quadrant. A second solution can produce the same tip position by rotating the roll angle by 180° and reversing the pitch angle, as expressed in Equations (14a) and (14b). The wrap operation returns the roll angle to the range of −180° to 180°. When the target lies directly along the forward shoulder axis, the pitch angle is zero, and the tip position is independent of the roll angle.

$$\theta_4^{(A)} = \text{atan2}\left(K_x, -K_y\right) \tag{13a}$$

$$\theta_5^{(A)} = \text{atan2}\left(\sqrt{K_x^2 + K_y^2}, K_z\right) \tag{13b}$$

$$\theta_4^{(B)} = \text{wrap}_{[-180^\circ, 180^\circ]}\left(\theta_4^{(A)} + 180^\circ\right) \tag{14a}$$

$$\theta_5^{(B)} = -\theta_5^{(A)} \tag{14b}$$

$$-90^\circ \le \theta_4^{(s)} \le 90^\circ, \qquad -90^\circ \le \theta_5^{(s)} \le 90^\circ, \qquad 0 \le d_6 \le 76 \text{ mm}, \qquad s \in \{A, B\} \tag{15}$$

Both angular solutions were evaluated against the physical joint limits given in Equation (15). For each feasible solution, the three gantry coordinates and the corresponding mini-arm joint variables formed the branch configuration vector in Equation (16a). Forward kinematics was then used to reconstruct the tip position using Equation (16b). The numerical residual between the reconstructed tip position and the desired target position was calculated using Equation (17) to assess the consistency of the inverse kinematics solution.

$$\mathbf{q}_b = [d_1, d_2, d_3, \theta_4, \theta_5, d_6]^T \tag{16a}$$

$$\hat{\mathbf{p}} = \begin{bmatrix} \hat{p}_x \\ \hat{p}_y \\ \hat{p}_z \end{bmatrix} = \mathbf{F}(\mathbf{q}_{\boldsymbol{b}}) \tag{16b}$$

$$\boldsymbol{\varepsilon} = \mathbf{p} - \hat{\mathbf{p}}, \qquad \|\boldsymbol{\varepsilon}\|_2 = \sqrt{(p_x - \hat{p}_x)^2 + \left(p_y - \hat{p}_y\right)^2 + (p_z - \hat{p}_z)^2} \tag{17}$$

A custom kinematics calculator was developed to evaluate the forward and inverse kinematics of each mini-arm for a given gantry position. Figure 14(a) illustrates the procedure for calculating the candidate joint configurations, checking the physical joint limits, and reconstructing the tip position using forward kinematics. Figure 14(b) shows the calculator interface, which allows the user to enter the gantry position and target coordinates, obtain the corresponding joint values, and verify the reconstructed tip position. Physical positioning accuracy was evaluated separately using the fabricated prototype and laboratory target station, as described in Section 3.

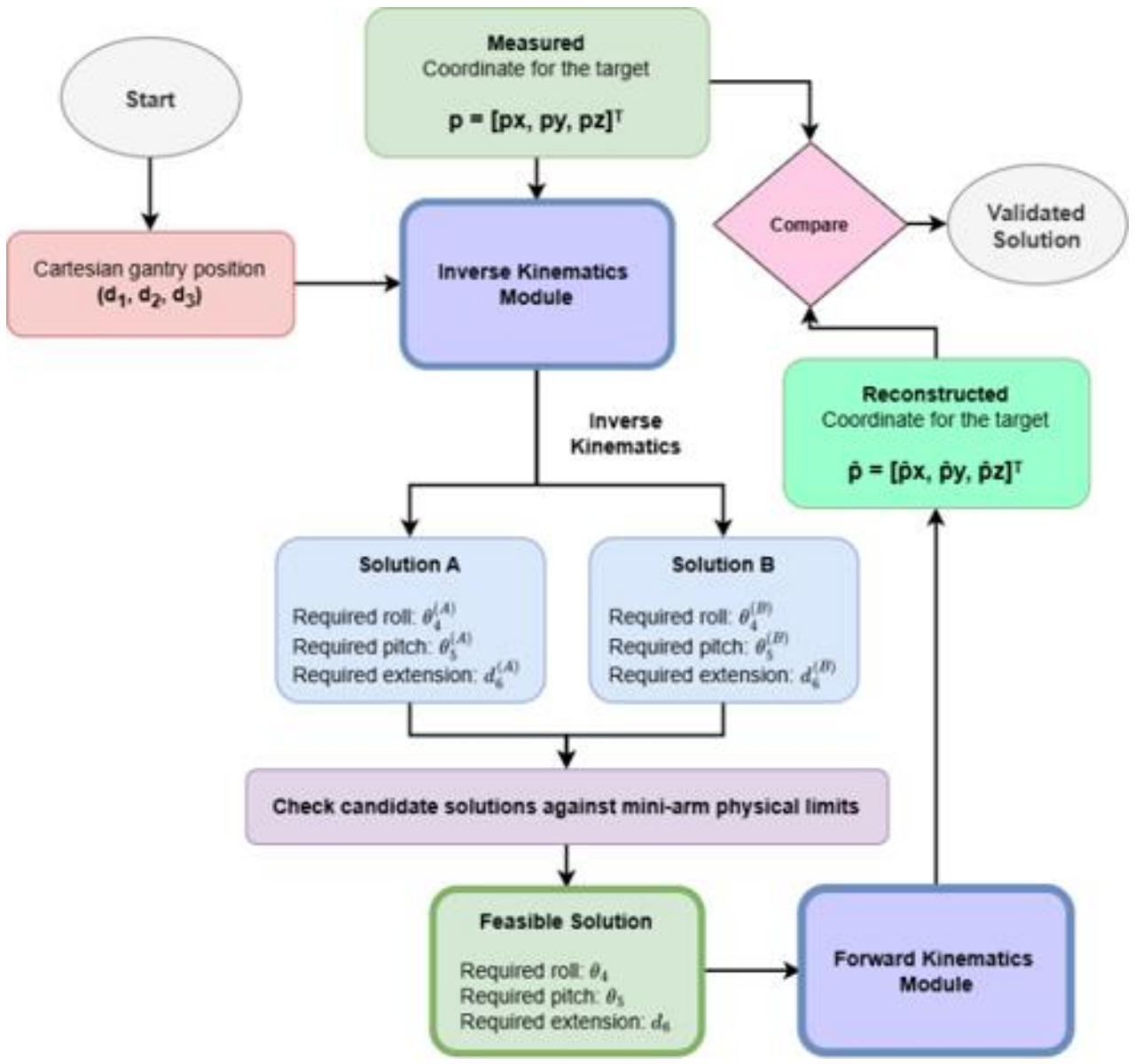

(a)

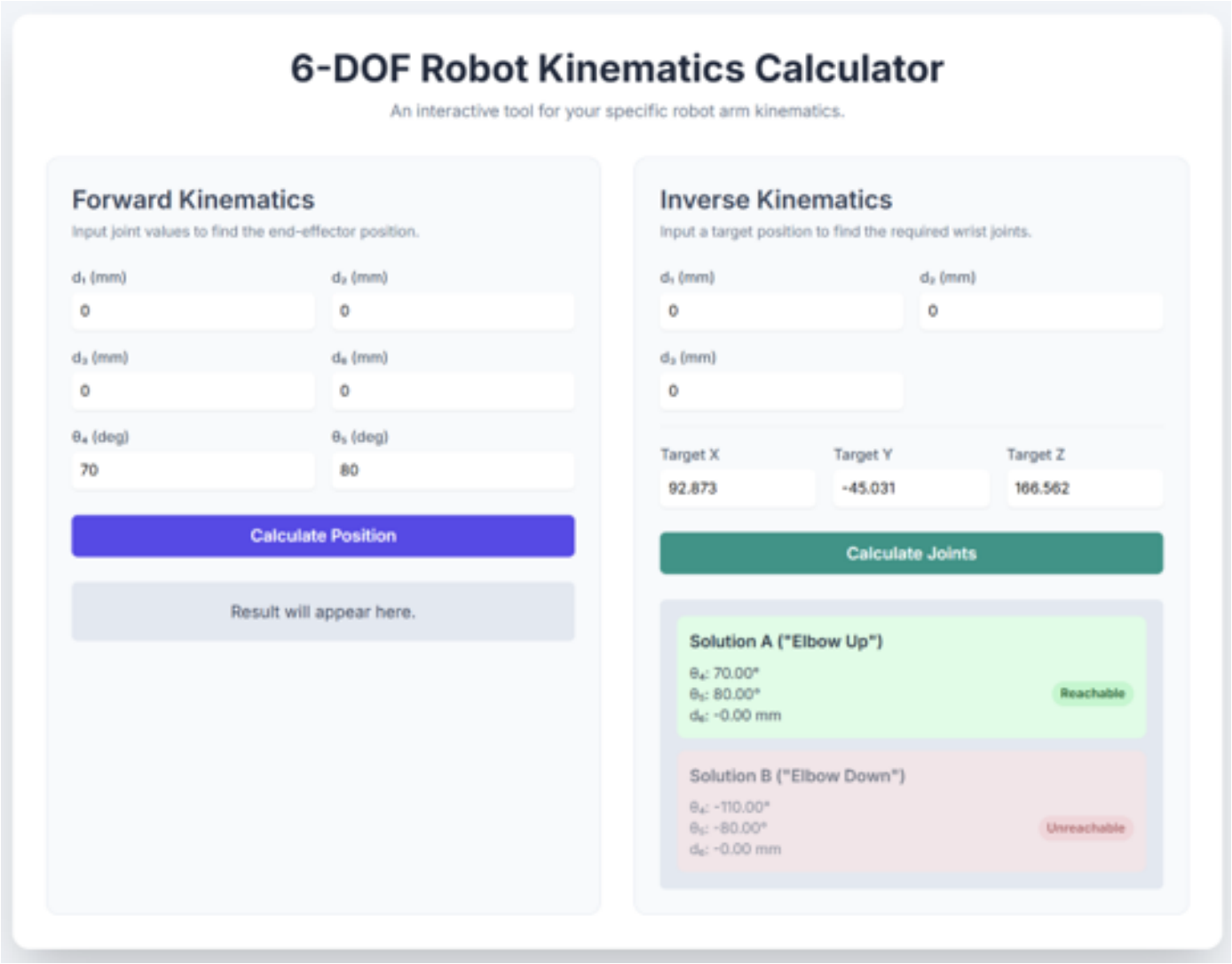

(b)

*Figure 14: (a) Data flow of the custom kinematics calculator showing target and gantry-position inputs, inverse-kinematics solution generation, physical-limit screening, forward-kinematics reconstruction, and validation of the selected solution. (b) Custom 6-DOF branch kinematics calculator developed to compute inverse kinematics, evaluate candidate solutions against physical joint limits, perform forward-kinematics validation, and verify target reachability before physical execution.*

### 2.5.2 Initial Depth Screening

Before evaluating target pairs, the task planner applied an initial depth filter to exclude targets outside the manipulator's geometric depth limits. The Cartesian gantry carriage traveled between 300 and 528 mm along the Z-axis. With the 156 mm mounting offset, the corresponding mini-arm shoulder depth ranged from 456 to 684 mm. When a mini-arm pointed directly along the positive Z-axis, the minimum reaching depth occurred with the gantry at its nearest position and the mini-arm fully retracted. The maximum reaching depth occurred with the gantry at its farthest position and the mini-arm fully extended, as given in Equations (18a) and (18b).

$$Z_{w,\min}^{(0^\circ)} = 456 + 178 = 634mm \tag{18a}$$

$$Z_{w,\max}^{(0^\circ)} = 684 + 254 = 938 mm \tag{18b}$$

Tilting the mini-arm reduces its projection along the Z-axis, allowing the tip to reach targets shallower than 634 mm. At a pitch angle of ±90°, the tip and shoulder lie at the same depth. Therefore, the planner applied the initial depth filter in Equation (18c) before evaluating three-dimensional reachability and target pairing.

$$456\ mm \leq Z_w \leq 938\ mm \tag{18c}$$

### 2.5.3 Target Pairing at a Shared Gantry Position

After the initial reachability screening, the planner evaluated candidate target pairs to determine whether both mini-arms could reach their assigned targets from a common gantry position. Within each candidate pair, the target with the larger world X-coordinate was assigned to the left mini-arm and the other to the right. To determine the initial gantry position along the X-axis, the planner subtracted the measured shoulder offsets, $b_L = +60$ mm and $b_R = -48$ mm, from the corresponding target coordinates and calculated their midpoint. The midpoint of the two target heights determined the initial gantry position along the Y-axis, as shown in Equations (19a) and (19b).

$$X_g = \frac{(X_L - b_L) + (X_R - b_R)}{2} \tag{19a}$$

$$Y_g = \frac{Y_L + Y_R}{2} \tag{19b}$$

At the calculated X-Y position, the planar distance between each shoulder and its assigned target was determined using Equation (20). If this distance exceeded the maximum radial reach of 254 mm, changing the gantry depth alone could not bring the target within reach. Otherwise, the minimum and maximum radial reaches, $R_{\min} = 178$ mm and $R_{\max} = 254$ mm, determined the allowable shoulder depth interval for each mini-arm.

$$d_{xy,i} = \sqrt{\left[X_i - \left(X_g + b_i\right)\right]^2 + \left(Y_i - Y_g\right)^2}, \qquad i \in \{L, R\} \tag{20}$$

$$Z_{s,\min,i} = Z_i - \sqrt{R_{\max}^2 - d_{xy,i}^2} \tag{21a}$$

$$Z_{s,\max,i} = \begin{cases} Z_i - \sqrt{R_{\min}^2 - d_{xy,i}^2}, & d_{xy,i} < R_{\min} \\ Z_i, & d_{xy,i} \geq R_{\min} \end{cases} \qquad i \in \{L, R\} \tag{21b}$$

The lower bound in Equation (21a) corresponds to the maximum extension of the mini-arm. The upper bound in Equation (21b) depends on the planar distance from the shoulder to the target. When this distance is less than 178 mm, the shoulder must remain behind the target to accommodate the minimum arm length. When the planar distance reaches or exceeds 178 mm, the shoulder can lie at the same depth as the target. The common shoulder depth interval was determined from the overlap of the two individual intervals using Equations (22a) and (22b).

$$Z_{\text{common},\min} = \max\left(Z_{s,\min,L}, Z_{s,\min,R}\right) \tag{22a}$$

$$Z_{\text{common,max}} = \min\left(Z_{s,\text{max},L}, Z_{s,\text{max},R}\right) \tag{22b}$$

When the two intervals overlapped according to Equation (23), the midpoint of the common interval was selected as the initial shoulder depth using Equation (24)

$$Z_{\text{common,min}} \leq Z_{\text{common,max}} \tag{23}$$

$$Z_s = \frac{Z_{\text{common,min}} + Z_{\text{common,max}}}{2} \tag{24}$$

The calculated gantry positions were constrained to the available travel limits. The planner then calculated the local target vector for each mini-arm and verified that both targets satisfied the radial reach requirements given in Equation (25).

$$\mathbf{K}_i = \begin{bmatrix} X_i - (X_g + b_i) \\ Y_i - Y_g \\ Z_i - Z_s \end{bmatrix}, \qquad 178 \leq \|\mathbf{K}_i\|_2 \leq 254 \text{ mm}, \qquad i \in \{L, R\} \tag{25}$$

Among the remaining targets with feasible partners, the planner prioritized those with the fewest available pairing options. For each selected target, the preferred partner was determined by minimizing the sum of the three-dimensional distance between the targets and twice the absolute difference in their required prismatic extensions. The selected pair was removed from further consideration, and the process was repeated until no additional feasible pairs remained. The resulting pairs were arranged in increasing order of the nearer target depth, and any remaining unpaired targets were approached individually

### 2.5.4 Execution & Configuration-Level Collision Check

Before each experimental run, the three gantry axes and both prismatic joints were homed using their limit switches, and the roll and pitch servos were set to their calibrated 0° positions. To check for potential collisions, each mini-arm was modeled as a line segment connecting its shoulder and tip. The minimum separation between the two segments was calculated using Equation (26), where $\mathbf{c}_L$ and $\mathbf{c}_R$ represent the closest points on the corresponding arm segments.

$$d_{\min} = \|\mathbf{c}_L - \mathbf{c}_R\|_2, \qquad d_{\min} < 44 \text{ mm} \Rightarrow \text{collision risk} \tag{26}$$

The calculated motion commands were transmitted to the Arduino Mega 2560. In the programmed master sequence, the gantry first moved simultaneously along the X and Y axes with both mini-arms retracted. The mini-arms then rotated to their required roll and pitch angles. To reduce the overall reaching time, the gantry advanced along the Z-axis while both mini-arms simultaneously extended toward their assigned targets. Both mini-arms were retracted and the gantry returned to its home depth before approaching the next target pair. Figure 15 summarizes the complete control sequence.

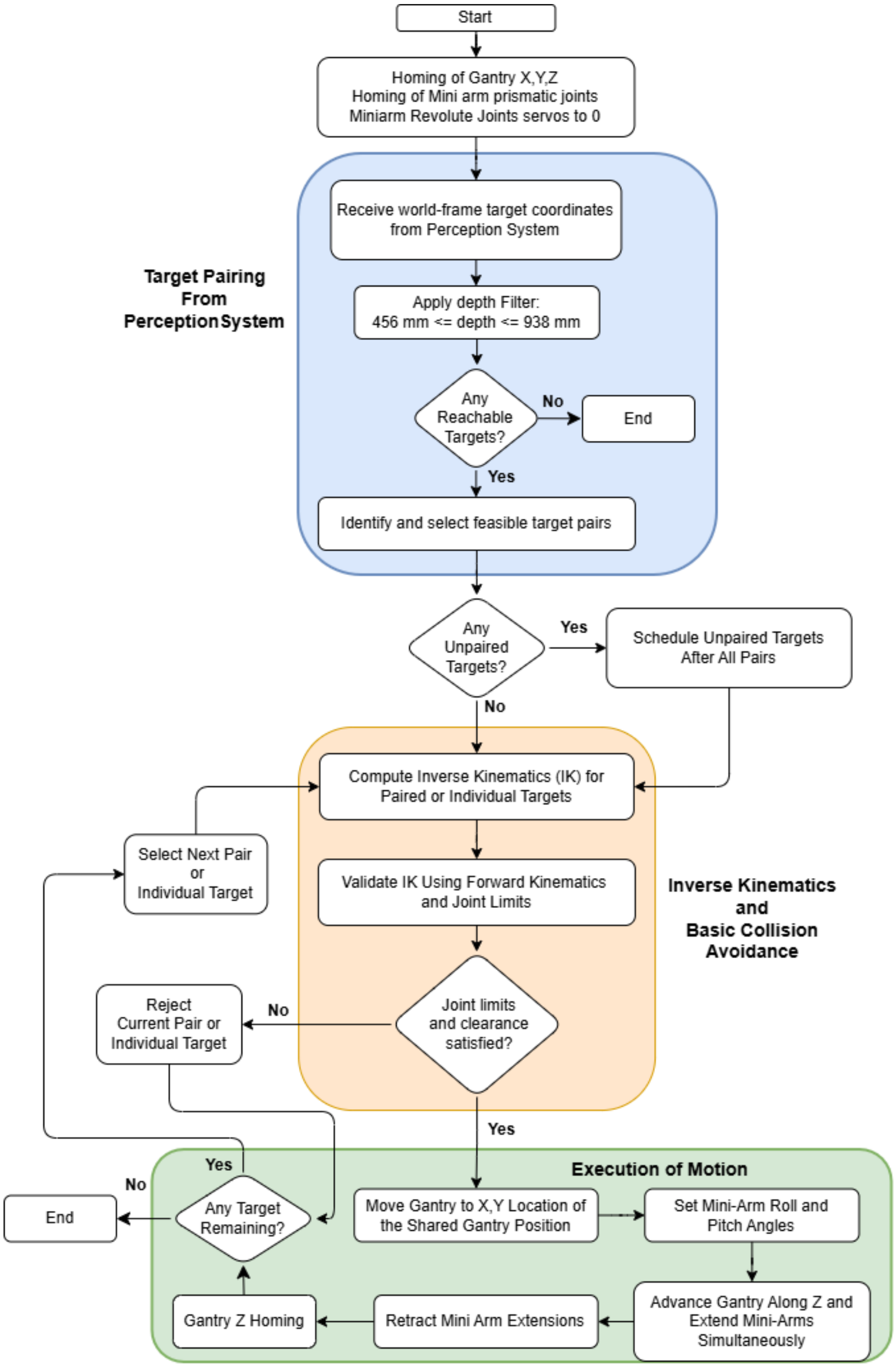

*Figure 15:Basic control workflow for dual mini arm system, showing the sequence from system initialization and target detection through coordinate transformation, reachability filtering, target pairing, inverse-kinematics validation, and safe hardware execution.*

# 3 Test & Evaluation

## 3.1 Experimental Setup and Target Layouts

The prototype was evaluated indoors using the adjustable target station shown in Figure 10. The stereo camera was mounted near the center of the frame, and the gantry carriage started each run from its home position at the far left. The center of each engraved target board served as the intended contact point for the mini-arm tip. Horizontal (X) and vertical (Y) positioning errors were measured using the 1 mm grid on the board. Depth error (Z) was measured using the scale on the target’s sliding mount.

Four target layouts were prepared by hand without fixed spacing. Targets were placed at different lateral positions, heights, and depths within the reachable workspace so that both mini-arms could reach their assigned targets from a shared gantry position. Across the four layouts, the target positions spanned approximately 697 mm horizontally (X), 340 mm vertically (Y), and 112 mm in depth (Z). Each layout was kept the same for the single-arm and dual-arm timing runs. In Test 4, the remaining target was reached individually after the four pairs. Table 4 summarizes the layouts used for timing and tip-positioning measurements.

*Table 4: Target layouts used to compare single-arm and dual-arm completion times and measure mini-arm tip positioning error*

| Test | Targets in each timed run | Pairs in dual-arm mode | Unpaired targets | Targets measured for tip error |
| --- | --- | --- | --- | --- |
| ***1*** | 10 | 5 | 0 | 10 |
| ***2*** | 10 | 5 | 0 | 10 |
| ***3*** | 10 | 5 | 0 | 10 |
| ***4*** | 9 | 4 | 1 | 0 |
| ***Total*** | **39** | **19** | **1** | **30** |

## 3.2 Evaluation Procedure and Performance Metrics

### 3.2.1 Cartesian Gantry Positioning Accuracy

During the accuracy runs, the robot was paused after the two mini-arms completed their reaching motions for each target pair. Measuring tapes attached along the X, Y, and Z axes of the Cartesian gantry were used to determine the actual carriage positions. The measured positions were then compared with the corresponding commanded positions. Because the two mini-arms shared the same carriage, each gantry measurement corresponded to one target pair. Each measurement was therefore counted once, giving five measurements per axis in each test and 15 measurements per axis across Tests 1 to 3. For each axis, signed gantry error was calculated by subtracting the measured position from the commanded position.

$$Movement\ error = commanded\ movement - measured\ movement$$

The mean absolute error (MAE) was calculated from the absolute error values, while the sample standard deviation (SD) was calculated from the signed errors. Both metrics were calculated separately for each test and across all 15 gantry positions.

### 3.2.2 Mini-Arm Tip Positioning Accuracy

Final tip positioning error was measured for the 30 targets in Tests 1 to 3 using the procedure illustrated in Figure 16. After each paired reach, both mini-arm tips were held at their final positions. If a tip stopped short, the target board was slid toward it until first contact. If the tip pushed the board backward, its displacement from the original position was read from the depth scale. The depth error ($e_Z$) was determined from the board displacement. With the board and tip in contact, the horizontal ($e_X$) and vertical ($e_Y$) offsets from the board center were read from the 1 mm engraved grid. For all three axes, positive errors indicated overshoot in the direction of movement, while negative errors indicated that the tip stopped short of the target. A reaching attempt was classified as successful when the final tip position was within ±10 mm of the target center on all three axes simultaneously, as defined in Equation (27). The overall success rate was calculated using Equation (28).

$$|e_X| \leq 10\text{mm}, \qquad |e_Y| \leq 10\text{mm}, \qquad |e_Z| \leq 10\text{mm} \tag{27}$$

$$Success\ rate = \frac{Number\ of\ attempts\ within\ \pm 10\ mm\ on\ all\ three\ axes}{total\ valid\ target\ attempts} \times 100 \tag{28}$$

For each attempt, the straight-line distance between the final tip position and the target center was also calculated using Equation (29).

$$e_{\mathrm{3D}} = \sqrt{e_X^2 + e_Y^2 + e_Z^2} \tag{29}$$

The MAE and sample standard deviation were calculated separately for each axis using the same procedure described in Section 3.2.1. The mean, standard deviation, minimum, and maximum values of the 3D positioning error were also determined. To examine how positioning errors varied across the workspace, the test number and target ID linked each measured tip error to its corresponding target coordinates and shared gantry position. Camera coordinates were obtained by reversing the transformation described in Section 2.4.3. The 30 targets in Tests 1 to 3 were grouped separately by viewing angle relative to the camera’s optical axis, camera depth ($Z_c$), and target height ($Y_w$), using the ranges listed in Table 7. The mean and sample standard deviation of the 3D positioning error and the signed vertical and depth errors were calculated for each group. Pearson’s correlation coefficient ($r$) was used to examine how signed depth error varied with target height and camera depth, and how signed vertical error varied with the straight-line distance between the camera and the target.

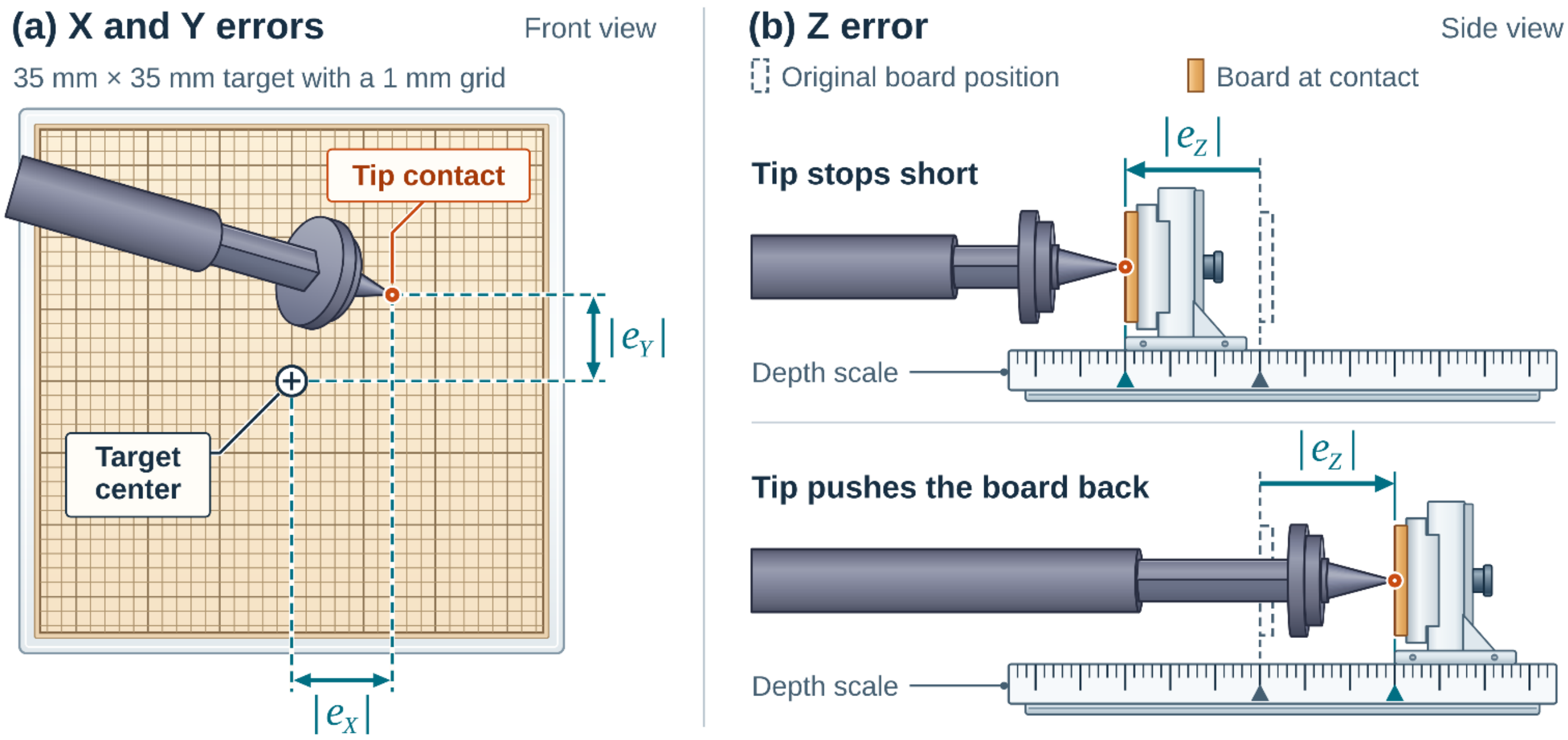

*Figure 16: Measurement of mini-arm tip positioning errors. (a) Horizontal (X) and vertical (Y) offsets between the target center and the tip contact point measured using the 1 mm engraved grid. (b) Depth (Z) error measured from the board’s displacement along the depth scale when the tip stops short (top) or pushes the board backward (bottom).*

### 3.2.3 Task Completion Time and Throughput

The time required to complete each of the four target layouts was measured in both single-arm and dual-arm operation. In single-arm mode, one mini-arm approached the targets one at a time. In dual-arm mode, both mini-arms extended simultaneously toward their assigned targets as the gantry advanced along the Z-axis. The unpaired target in Test 4 was approached by one mini-arm. Timing runs were conducted separately from the positioning accuracy measurements. Each run began with the gantry at its home position, both mini-arms fully retracted (0 mm extension), and their roll and pitch angles set to 0°. A stopwatch recorded the time from the robot’s first movement until the final reaching motion was complete. Each target in a pair was counted separately when calculating average time per target and target-reaching throughput.

$$Average\ time\ per\ target\ (s/target) = \frac{Total\ completion\ time(s)}{Number\ of\ targets\ approached}$$

$$Target-reaching\ throughput\ (targets/s) = \frac{Number\ of\ targets\ approached}{total\ completion\ time\ (s)}$$

For each layout, speedup was calculated by dividing the single-arm time by the dual-arm time. The time saved was expressed as a percentage of the single-arm time. For the overall comparison, the four run times were summed separately for single-arm and dual-arm operation.

## 3.3 Results

Across five training runs, the YOLO11n detector achieved a mean precision of 99.94%, recall of 98.99%, and F1-score of 99.46% on the 25 held-out test images containing 243 target instances. The physical evaluation included Cartesian gantry positioning accuracy and final mini-arm tip positioning accuracy in Tests 1 to 3, followed by a comparison of task completion time and throughput across all four target layouts.

### 3.3.1 Physical Reaching Accuracy Result and Operational Observations

Across Tests 1 to 3, the gantry moved to a shared position for each of the 15 target pairs. The mean absolute difference between the commanded and measured carriage positions was 1.03 mm along the lateral axis (X), 0.53 mm along the vertical axis (Y), and 0.40 mm along the depth axis (Z), as shown in Table 5. The X-axis had the largest mean absolute error in each test, ranging from 0.60 mm in Test 3 to 1.70 mm in Test 1. The mean absolute errors along Y and Z were below 1 mm in all three tests.

*Table 5: Cartesian gantry positioning errors along the lateral (X), vertical (Y), and depth (Z) axes in the three accuracy tests. All values are in millimeters.*

| Axis | Metric | Test 1 | Test 2 | Test 3 | Overall |
| --- | --- | --- | --- | --- | --- |
| **Gantry X (Lateral Axis)** | Mean absolute error (MAE) (mm) | 1.70 | 0.80 | 0.60 | 1.03 |
| | Standard deviation (SD) (mm) | 2.25 | 0.94 | 0.82 | 1.43 |
| **Gantry Y (Vertical Axis)** | Mean absolute error (MAE) (mm) | 0.80 | 0.50 | 0.30 | 0.53 |
| | Standard deviation (SD) (mm) | 0.27 | 0.35 | 0.27 | 0.35 |
| **Gantry Z (Depth Axis)** | Mean absolute error (MAE) (mm) | 0.50 | 0.30 | 0.40 | 0.40 |
| | Standard deviation (SD) (mm) | 0.35 | 0.27 | 0.22 | 0.28 |

Figure 17 shows the signed gantry positioning errors along the X, Y, and Z axes in Tests 1 to 3. The largest deviation was −4.5 mm along X at the third target pair in Test 1, while the Y- and Z-axis errors remained within ±1 mm at all 15 gantry positions.

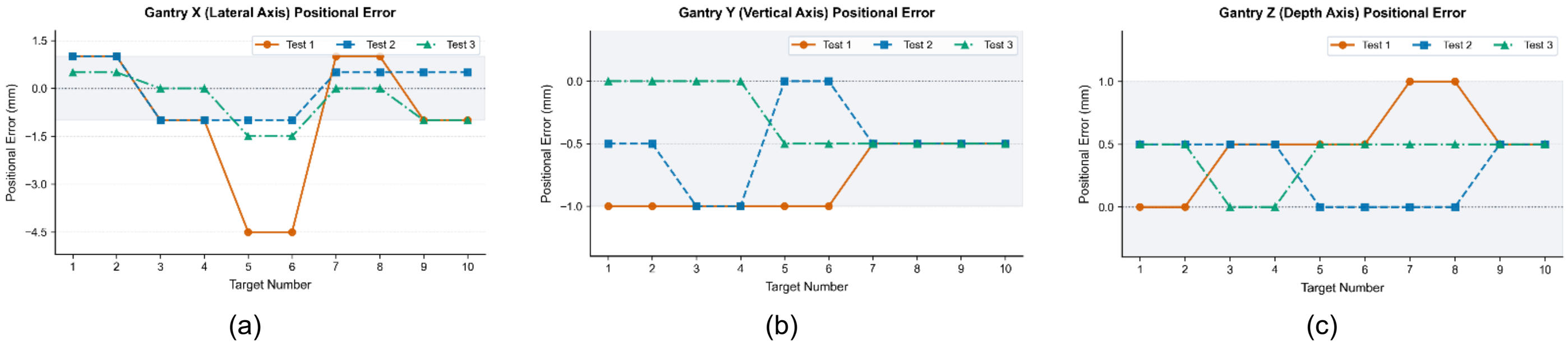

*Figure 17: Signed Cartesian gantry positioning error (commanded minus measured position) along the (a) lateral (X), (b) vertical (Y), and (c) depth (Z) axes in Tests 1 to 3. Each test included 10 targets in five consecutive pairs. Both targets in each pair share the same gantry reading. The dotted line marks zero error, and the shaded band spans −1 to +1 mm.*

### 3.3.2 Final Tip Positioning Accuracy

Across Tests 1 to 3, the mini-arm tips finished within ±10 mm of the target center along all three axes in 26 of 30 attempts (86.7%), as shown in Table 6. The three-dimensional positioning error averaged 8.49 ± 3.12 mm and ranged from 3.61 to 15.50 mm. The mean absolute error was 2.50 mm in the lateral direction (X), 4.75 mm in the vertical direction (Y), and 5.45 mm in depth (Z). Depth had the largest mean absolute error in Tests 1 and 2, while vertical error was largest in Test 3.

*Table 6: Final mini-arm tip positioning errors and target attempts within tolerance in Tests 1 to 3. All error values are in millimeters.*

| Axis | Metric | Test 1 | Test 2 | Test 3 | Overall |
| --- | --- | --- | --- | --- | --- |
| **Lateral Axis** (X) | Mean absolute error (MAE) (mm) | 2.55 | 2.75 | 2.20 | 2.50 |
| | Standard deviation (SD) (mm) | 2.18 | 3.50 | 2.04 | 2.64 |
| **Vertical Axis** (Y) | Mean absolute error (MAE) (mm) | 3.30 | 4.95 | 6.00 | 4.75 |
| | Standard deviation (SD) (mm) | 2.12 | 3.06 | 3.87 | 3.19 |
| **Depth Axis** (Z**)** | Mean absolute error (MAE) (mm) | 5.45 | 5.70 | 5.20 | 5.45 |
| | Standard deviation (SD) (mm) | 6.29 | 6.62 | 5.39 | 6.40 |
| **3D positioning error** | Mean ± standard deviation (mm) | 7.79 ± 2.74 | 8.80 ± 2.83 | 8.87 ± 3.87 | 8.49 ± 3.12 |
| | Minimum to maximum range (mm) | 3.77 to 13.04 | 4.47 to 13.15 | 3.61 to 15.50 | 3.61 to 15.50 |
| **Attempts within tolerance** | Count (%) | 9/10 (90%) | 9/10 (90%) | 8/10 (80%) | 26/30 (86.7%) |

***Note:*** *A reaching attempt was considered successful when the tip positioning error remained within ±10 mm along all three axes simultaneously.*

Figure 18 shows how the signed mini-arm tip positioning error varied across individual targets in Tests 1 to 3. All 30 reaches were within ±10 mm in the lateral direction. In Tests 1 and 2, one reach per test fell outside the depth tolerance. In Test 3, two reaches fell outside the vertical tolerance, and one of these also fell outside the depth tolerance. Both mini-arm tips remained within the prescribed tolerance in 11 of the 15 target pairs (73.3%), while one tip exceeded the tolerance in each of the remaining four pairs.

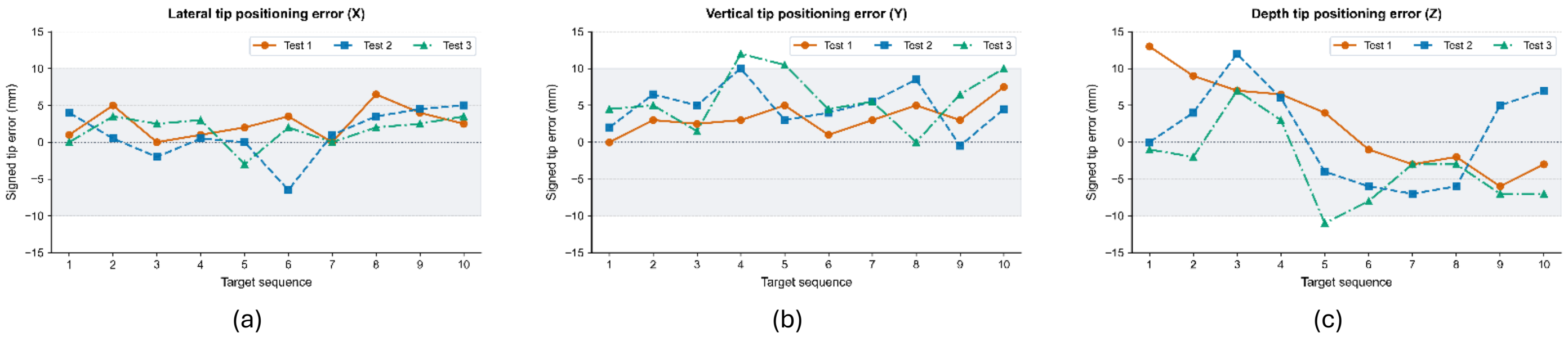

*Figure 18: Signed mini-arm tip positioning errors along the (a) lateral (X), (b) vertical (Y), and (c) depth (Z) axes in Tests 1 to 3. Each line represents one test, with the 10 targets plotted in their recorded order. Panel (c) uses the corrected depth measurements. The dotted line marks zero error, and the shaded band shows the ±10 mm tolerance on each axis.*

### 3.3.3 Spatial Patterns in Tip Positioning Error

Table 7 summarizes the mini-arm tip positioning errors according to camera viewing angle, camera depth, and target height across Tests 1 to 3. The mean 3D positioning error increased from 7.78 mm near the center of the camera view to 9.72 mm in the outer region. Similarly, the mean 3D positioning error increased from 7.85 mm in the near-depth region to 9.43 mm in the far-depth region. Although the upper and lower regions of the workspace had similar mean 3D positioning errors, their mean signed depth errors differed considerably, changing from +4.28 mm in the upper region to −4.64 mm in the lower region.

*Table 7: Mini-arm tip positioning errors grouped by camera viewing angle, camera depth, and target height across Tests 1 to 3. Values are expressed as mean ± standard deviation in millimeters.*

| Spatial Grouping | Zone | No of Targets ($N$) | 3D Tip Error (mm) | Depth Error, $e_Z$ (mm) | Vertical Error, $e_Y$ (mm) |
|---|---|---|---|---|---|
| **Camera View Angle** | Center ($< 15°$) | 14 | $7.78 \pm 2.89$ | $+3.07 \pm 4.81$ | $+3.93 \pm 3.19$ |
| | Mid ($15° \ to \ 22°$) | 8 | $8.49 \pm 3.78$ | $-4.62 \pm 5.37$ | $+4.69 \pm 3.41$ |
| | Outer ($> 22°$) | 8 | $9.72 \pm 2.79$ | $-0.31 \pm 7.37$ | $+6.12 \pm 2.86$ |
| **Camera Depth ($Z_c$)** | Near ($\leq 850$ mm) | 11 | $7.85 \pm 3.22$ | $+5.50 \pm 4.85$ | $+3.09 \pm 1.97$ |
| | Mid ($850 \text{ mm} < Z_c \leq 900 \text{ mm}$) | 13 | $8.59 \pm 2.87$ | $-1.46 \pm 5.09$ | $+5.23 \pm 3.76$ |
| | Far ($> 900$ mm) | 6 | $9.43 \pm 3.72$ | $-6.33 \pm 2.80$ | $+6.58 \pm 2.62$ |
| **Target Height ($Y_w$)** | Upper ($> 350$ mm) | 16 | $8.55 \pm 3.10$ | $+4.28 \pm 5.36$ | $+4.16 \pm 3.41$ |
| | Lower ($\leq 350$ mm) | 14 | $8.41 \pm 3.26$ | $-4.64 \pm 3.52$ | $+5.36 \pm 2.92$ |

Figure 19(a) shows the spatial distribution of 3D tip positioning errors across the camera’s field of view. Higher mean positioning errors were observed in the outer region than in the central region in Tests 2 and 3, although this pattern was reversed in Test 1. Signed depth error showed a strong positive correlation with target height ($r = 0.79$), as shown in Figure 19(b). This relationship was consistent across all three tests, with correlation coefficients of 0.89, 0.91, and 0.75, respectively. Signed vertical error showed a moderate positive correlation with the direct camera-to-target distance ($r = 0.42$), while signed depth error showed a strong negative correlation with camera depth ($r = -0.74$), as illustrated in Figure 19(c) and Figure 19(d), respectively.

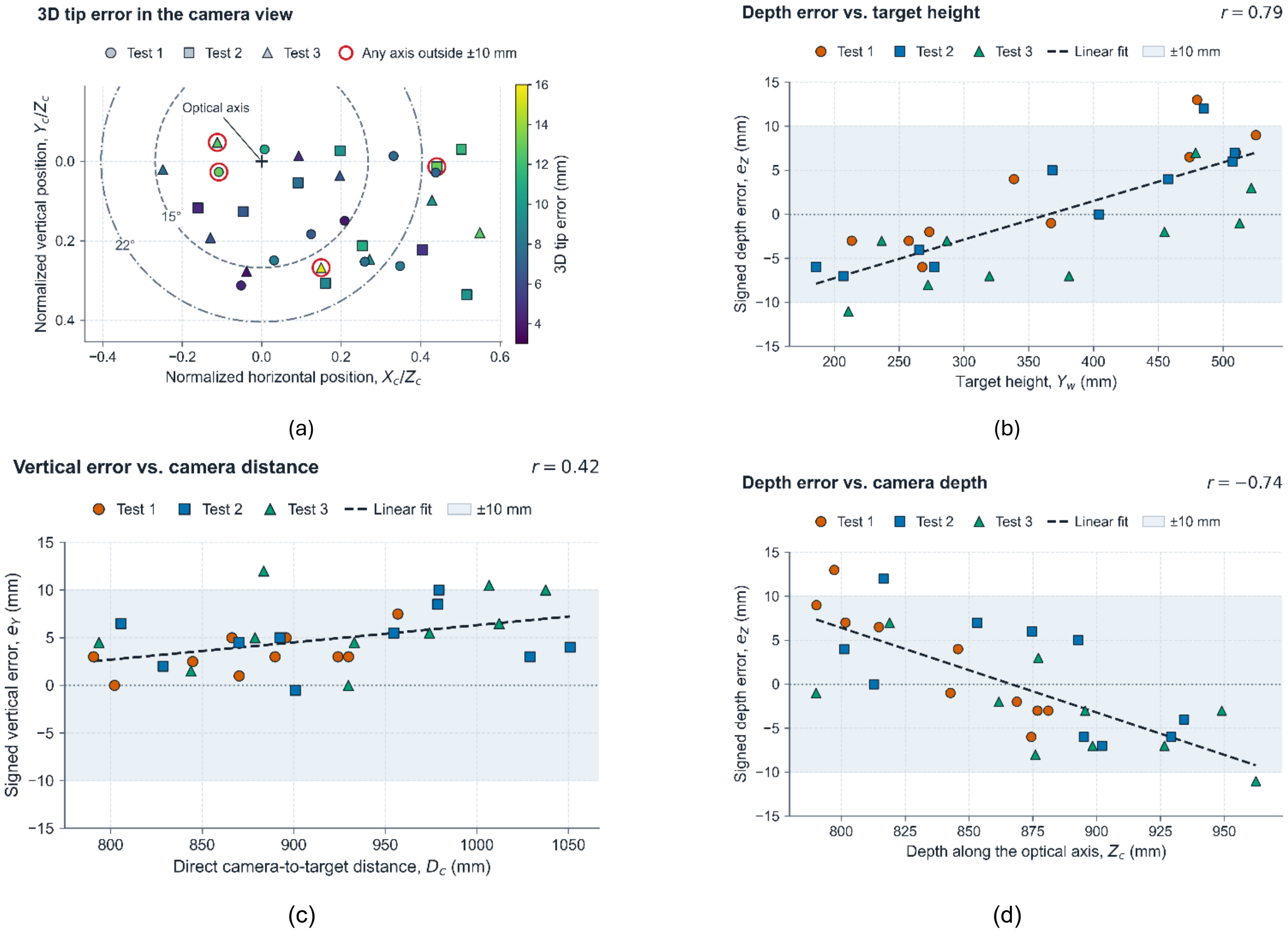

*Figure 19: Spatial variation in mini-arm tip positioning errors across 30 target reaches in Tests 1 to 3. (a) Three-dimensional tip positioning errors mapped onto the normalized camera view, with angular boundaries at 15° and 22°. Red circles indicate attempts exceeding the ±10 mm tolerance along at least one axis. (b) Signed depth error versus target height. (c) Signed vertical error versus direct camera-to-target distance. (d) Signed depth error versus camera depth. In panels (b), (c), and (d), dashed lines represent linear regression fits, shaded regions indicate the ±10 mm tolerance, and r denotes Pearson’s correlation coefficient.*

### 3.3.4 Task Completion Time and Throughput

Dual-arm operation reduced completion time in all four target layouts (Table 8). The time reduction ranged from 32.1% in Test 4, which included one unpaired target, to 46.4% in Test 3. Completing the reaching motions for the same 39 target positions took 797.4 s with one mini-arm and 480.0 s with two mini-arms, a 39.8% reduction in total time and a 1.66× speedup. The average time per target decreased from 20.45 to 12.31 s, while target-reaching throughput increased by 66.1%, from 0.049 to 0.081 targets/s.

*Table 8: Comparison of single-arm and dual-arm task completion times, percentage time reduction, and speedup across four target layouts.*

| Test | Targets | Dual-Arm Time (sec) | Single-Arm Time (sec) | Time Reduction (%) | Speedup |
|---|---|---|---|---|---|
| **1** | 10 | 107.9 | 185.8 | 41.9 | 1.72× |
| **2** | 10 | 118.7 | 189.4 | 37.3 | 1.60× |
| **3** | 10 | 124.0 | 231.5 | 46.4 | 1.87× |
| **4** | 9 | 129.4 | 190.7 | 32.1 | 1.47× |
| **Overall** | **39** | **480.0** | **797.4** | **39.8** | **1.66×** |

Across Tests 1 to 3, each layout contained 10 targets grouped into five pairs**.** The dual-arm completion times ranged from 107.9 sec to 124.0 sec, compared with 185.8 sec to 231.5 sec for single-arm operation. The corresponding time reductions ranged from 37.3% to 46.4%, with speedups of 1.60× to 1.87×. On average, the dual-arm mode completed the 10-target layouts in 116.9 sec, compared with 202.2 sec for the single-arm mode, resulting in a 42.2% reduction in completion time and a 1.73× speedup. As shown in Figure 20, the time saved by using two mini-arms across all four layouts ranged from 61.3 s in Test 4 to 107.5 s in Test 3.

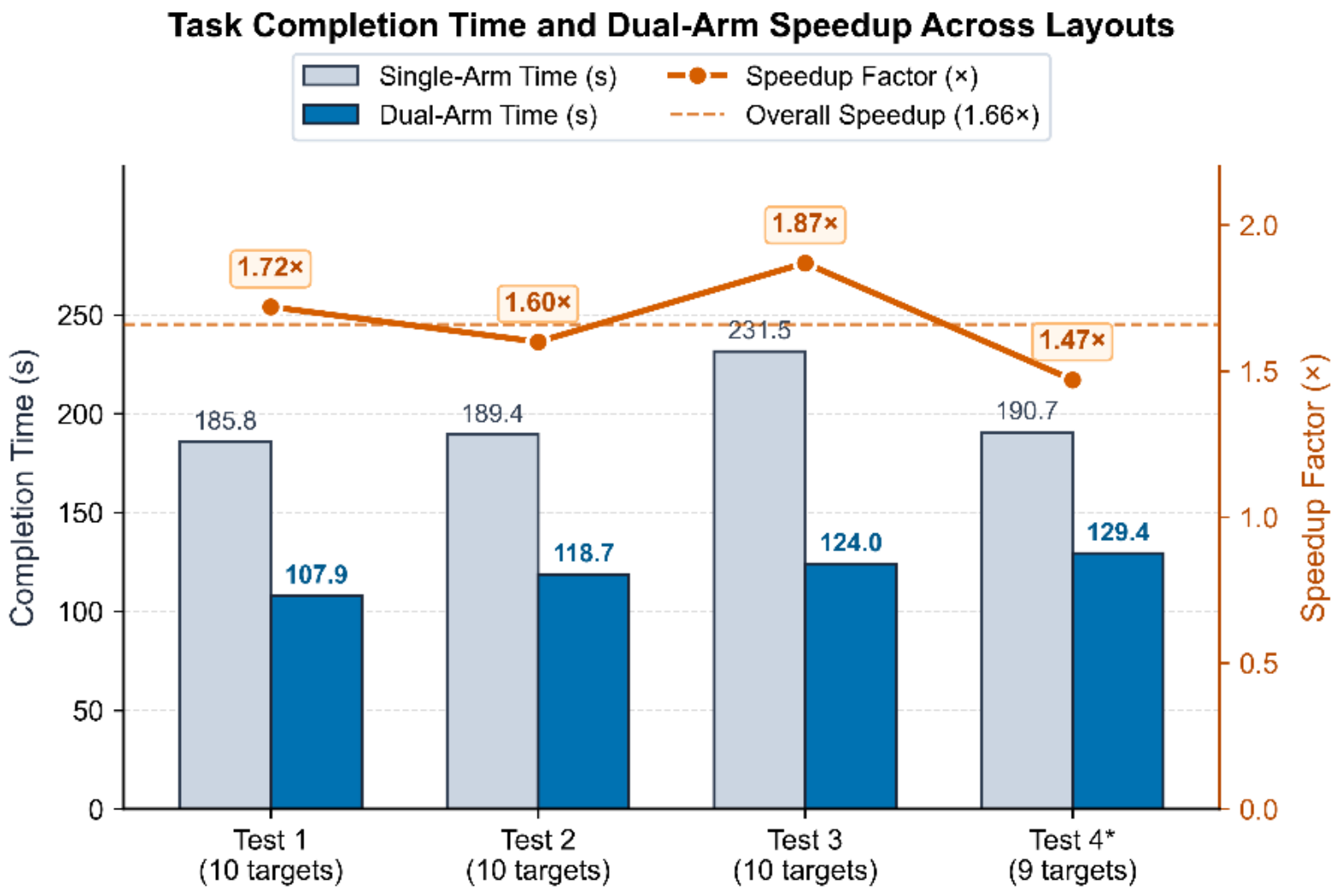

*Figure 20: Single-arm and dual-arm task completion times across four target layouts. The bars show completion time in seconds (left axis), and the solid line shows the speedup for each layout, calculated as single-arm time divided by dual-arm time (right axis). The dashed line marks the overall speedup of 1.66×, calculated from the total times for all 39 targets. *Test 4 included four target pairs and one unpaired target.*

# 4 Discussion

The experimental results demonstrated the ability of the proposed hybrid manipulator to detect laboratory targets, determine their three-dimensional positions, and coordinate two mini-arms to reach separate targets simultaneously. Although the YOLO11n detector achieved high precision and recall, accurate physical reaching also depended on stereo-depth estimation, camera-to-robot coordinate transformation, Cartesian gantry positioning, and individual mini-arm movements.

## 4.1 Cartesian Gantry Positioning Accuracy

Since both mini-arms share the same carriage, any translational error in the gantry position shifts both mini-arm shoulders by the same amount. The gantry maintained positioning errors within ±1 mm along the Y and Z axes at all 15 gantry positions and along the X-axis at 13 of the 15 positions (Table 5 and Figure 17). The relatively higher mean absolute error along the X-axis was influenced by a deviation of −4.5 mm at the third target pair in Test 1. However, both mini-arm tips remained within the predefined positioning tolerance during this reach. During the second target pair in Test 3, no measurable gantry positioning error was recorded along any of the three axes. Nevertheless, the two mini-arms exhibited vertical positioning errors of 1.5 mm and 12.0 mm, respectively (Figure 17(b) and Figure 18(b)). This difference indicates that gantry positioning errors alone could not explain the observed tip positioning errors. The accuracy of target localization and individual mini-arm movements must also be considered.

## 4.2 Final Mini-Arm Tip Positioning Accuracy

The mean 3D tip positioning error was 8.49 mm, with 86.7% of individual reaching attempts remaining within the prescribed tolerance. Although the Cartesian gantry exhibited its largest positioning error along the X-axis, the mini-arm tips exhibited their smallest mean absolute error along this direction (Table 6). All four unsuccessful attempts exceeded the vertical or depth tolerance, indicating that improvements along these two directions would be particularly important for increasing reaching accuracy (Figure 18).

The mechanical configuration of the mini-arms may partly explain the observed positioning errors. A small deviation in the pointing direction produces a larger tip displacement as the arm extends. For example, a 1° deviation would result in approximately 3.1 mm of tip displacement at the minimum reach of 178 mm and 4.4 mm at the maximum reach of 254 mm. A slight downward deflection of the Cartesian gantry was also observed as the Z-axis extended farther from its support, which may have contributed to the vertical positioning error. However, the individual effects of these mechanical factors were not isolated experimentally.

For applications involving simultaneous reaching of neighboring fruit, the accuracy of both mini-arms during the same reaching motion is particularly important. Although 86.7% of individual attempts met the prescribed tolerance, both tips met the tolerance simultaneously in 73.3% of the target pairs. This difference highlights the importance of maintaining individual arm accuracy as the number of simultaneously operating mini-arms increases.

## 4.3 Spatial Variation in Positioning Errors

The mean 3D positioning error increased from 7.78 mm near the center of the camera view to 9.72 mm in the outer region (Table 7). However, this pattern was observed in only two of the three tests, providing limited evidence of a consistent reduction in positioning accuracy near the edges of the camera view. Uncertainty in bounding-box center estimation and stereo-depth measurements may contribute to such spatial variations.

A more consistent relationship was observed between target height and signed depth error across all three tests (Figure 19(b)). The mean signed depth error changed from +4.28 mm in the upper region to −4.64 mm in the lower region. One possible explanation is a small difference between the actual camera mounting angle and the angle used in the coordinate transformation. Since both vertical and depth coordinates contribute to estimating target depth in the robot frame (Section 2.4.3), angular misalignment could produce depth errors that vary with target height. The opposite directions of these errors also suggest that a constant depth correction could improve accuracy in one region while reducing it in another.

The moderate positive correlation between signed vertical error and camera-to-target distance (Figure 19(c)) may also reflect residual camera alignment errors, since a small angular deviation can produce a larger positional displacement at greater distances. Signed depth error exhibited a negative correlation with camera depth (Figure 19(d)). However, target height and camera depth were themselves related because of the inclined camera mounting arrangement. Consequently, their individual effects on positioning accuracy could not be established independently.

## 4.4 Throughput Performance of the Dual-Arm Architecture

Dual-arm operation reduced the total completion time by 39.8% and increased target-reaching throughput by 66.1% across the four experimental layouts (Table 8). By organizing 38 targets into 19 pairs and approaching the remaining target individually, the number of reaching sequences decreased from 39 to 20. Although pairing reduced the number of reaching sequences by half in Tests 1 to 3, the corresponding speedup was 1.73×. Both mini-arms still depend on the shared gantry for positioning and must complete their coordinated movements before proceeding to the next target pair.

The lowest speedup of 1.47× was observed in Test 4, where one target required an individual reaching motion (Figure 20). However, the variation in speedup among the three fully paired layouts (1.60× to 1.87×) suggests that target distribution and movement requirements may also influence throughput. These findings highlight the importance of target pairing and movement planning in achieving higher throughput under varying target arrangements.

## 4.5 Agricultural Implications, Limitations and Future Work

The proposed architecture was motivated by the limited space available for multiple robotic arms to approach neighboring fruit within dense crop canopies, as illustrated in Figure 1 and Figure 8(c). By combining a shared Cartesian gantry with compact mini-arms, the proposed design allows multiple targets to be approached simultaneously without duplicating the entire positioning structure. This arrangement may reduce the space and hardware requirements associated with conventional multi-arm systems. The modular design also provides the opportunity to incorporate additional mini-arms on the same gantry, provided that sufficient targets can be reached simultaneously while avoiding collisions between the arms and surrounding vegetation.

The present study was limited to controlled laboratory conditions, where targets were manually distributed within the reachable workspace to permit target pairing. In agricultural environments, irregular fruit distribution, variations in fruit size and depth, and occlusion by leaves and stems may affect target detection, reachability, and pairing opportunities. Furthermore, the experimental evaluation focused on target reaching, and the time required for fruit detachment and handling was excluded. Consequently, the measured throughput improvement represents the performance of the reaching operation, while its contribution to overall harvesting throughput requires further evaluation under field conditions.

Future work will focus on improving target localization, positioning accuracy, and coordinated operation of multiple mini-arms. Comparing camera-estimated target coordinates with independently measured reference positions throughout the workspace would help distinguish localization errors from mechanical positioning errors. An eye-in-hand camera configuration could also provide closer views of individual targets and enable visual correction during the final approach. Further evaluation with additional mini-arms, more complex target distributions, and actual fruit clusters will help determine the scalability of the proposed architecture and its ability to maintain positioning accuracy and throughput under agricultural operating conditions.

# 5 Conclusion

This study developed and experimentally evaluated a 9-DOF hybrid robotic manipulator to address the need for higher operational throughput within the limited space available in dense fruit canopies. The proposed system combines a shared 3-DOF Cartesian gantry with two compact, independently actuated 3-DOF mini-arms. The integration of rotational and telescopic movements enabled each mini-arm to reach targets at different positions and depths while maintaining a compact mechanical structure with a limited number of joints.

The developed kinematic model and inverse kinematics solutions enabled the determination of shared gantry positions and individual mini-arm configurations for simultaneous target reaching. The integration of stereo vision, coordinate transformation, target pairing, collision checking, and motion control allowed the fabricated prototype to translate detected target positions into coordinated physical movements. The experimental results established the feasibility of using multiple compact mini-arms for concurrent target reaching without requiring a separate full-size positioning structure for each arm.

The prototype achieved a mean 3D tip positioning error of 8.49 mm, with 86.7% of individual reaching attempts and 73.3% of paired reaching attempts satisfying the predefined ±10 mm positioning tolerance along all three axes. Spatial analysis revealed a consistent relationship between target height and signed depth error across the three accuracy tests. These findings indicate that further improvements in camera calibration, target localization, and mechanical positioning could enhance reaching accuracy throughout the workspace.

Across the four experimental layouts, dual-arm operation reduced the total time required to approach 39 targets from 797.4 to 480.0 s. The average reaching time per target decreased from 20.45 to 12.31 s, corresponding to a 39.8% reduction in completion time and a 66.1% increase in target-reaching throughput. Dual-arm operation achieved an overall speedup of 1.66× across all four layouts and 1.73× across the three fully paired layouts, highlighting the importance of effective target pairing.

The proposed architecture provides a basis for extending the dual-arm prototype to a system with multiple compact mini-arms operating from a shared gantry. Further evaluation under field conditions is required to establish its performance in the presence of irregular fruit distributions, foliage, and other canopy obstructions. The use of 3D-printed components, three actuated joints per mini-arm, and a shared positioning structure also offers the potential to limit the additional hardware cost of increasing the number of arms. By achieving millimeter-scale positioning accuracy and substantially increasing target-reaching throughput with a compact mechanical design, the developed concept provides a promising foundation for affordable agricultural robotic systems capable of approaching neighboring fruit simultaneously within the confined spaces of dense crop canopies.

# Funding

This material is based upon work that is supported by the National Institute of Food and Agriculture, U.S. Department of Agriculture, Hatch project under accession number 159070. This publication is a contribution of the Mississippi Agricultural and Forestry Experiment Station, Mississippi State University.

# Declaration of Competing Interest

The authors declare no conflict of interest.

# Acknowledgment

We would like to acknowledge the Agricultural Autonomy Institute and the Department of Agricultural & Biological Engineering at Mississippi State University for their assistance and support.

# References

[1] S. Ayoub, “H-2A program use continues to soar,” American Farm Bureau Federation, Jan. 22, 2026. Accessed Sep. 27, 2026. https://www.fb.org/intel/markets/h-2a-program-use-continues-to-soar

[2] V. Rajendran *et al.*, “Towards autonomous selective harvesting: A review of robot perception, robot design, motion planning and control,” *Journal of Field Robotics*, vol. 41, no. 7, pp. 2247-2279, 2024. https://doi.org/10.1002/rob.22230

[3] Y. Jin *et al.*, “Deep learning in produce perception of harvesting robots: A comprehensive review,” *Applied Soft Computing*, vol. 174, Art. no. 112971, 2025. https://doi.org/10.1016/j.asoc.2025.112971

[4] R. Arikapudi and S. G. Vougioukas, “Robotic tree-fruit harvesting with telescoping arms: A study of linear fruit reachability under geometric constraints,” *IEEE Access*, vol. 9, pp. 17114-17126, 2021. https://doi.org/10.1109/ACCESS.2021.3053490

[5] T. Jin and X. Han, “Robotic arms in precision agriculture: A comprehensive review of the technologies, applications, challenges, and future prospects,” *Computers and Electronics in Agriculture*, vol. 221, Art. no. 108938, 2024. https://doi.org/10.1016/j.compag.2024.108938

[6] J. Chen *et al.*, “Balancing accuracy and efficiency: The status and challenges of agricultural multi-arm harvesting robot research,” *Agronomy*, vol. 14, no. 10, Art. no. 2209, 2024. https://doi.org/10.3390/agronomy14102209

[7] H. Gharakhani, J. A. Thomasson, Y. Lu, and K. R. Reddy, “Field test and evaluation of an innovative vision-guided robotic cotton harvester,” *Computers and Electronics in Agriculture*, vol. 225, Art. no. 109314, 2024. https://doi.org/10.1016/j.compag.2024.109314

[8] G. Ren *et al.*, “Mobile robotics platform for strawberry sensing and harvesting within precision indoor farming systems,” *Journal of Field Robotics*, vol. 41, no. 7, pp. 2047-2065, 2024. https://doi.org/10.1002/rob.22207

[9] N. Cretescu, M. Neagoe, and R. Saulescu, “Dynamic analysis of a Delta parallel robot with flexible links and joint clearances,” *Applied Sciences*, vol. 13, no. 11, Art. no. 6693, 2023. https://doi.org/10.3390/app13116693

[10] M. A. Laribi, L. Romdhane, and S. Zeghloul, “Analysis and dimensional synthesis of the DELTA robot for a prescribed workspace,” *Mechanism and Machine Theory*, vol. 42, no. 7, pp. 859-870, 2007. https://doi.org/10.1016/j.mechmachtheory.2006.06.012

[11] L. Tituaña, A. Gholami, Z. He, Y. Xu, M. Karkee, and R. Ehsani, “A small autonomous field robot for strawberry harvesting,” *Smart Agricultural Technology*, vol. 8, Art. no. 100454, 2024. https://doi.org/10.1016/j.atech.2024.100454

[12] H. Williams *et al.*, “Improvements to and large-scale evaluation of a robotic kiwifruit harvester,” *Journal of Field Robotics*, vol. 37, no. 2, pp. 187-201, 2020. https://doi.org/10.1002/rob.21890

[13] Q. Feng *et al.*, “Design and test of a four-arm apple harvesting robot,” *Transactions of the Chinese Society of Agricultural Engineering*, vol. 39, no. 13, pp. 25-33, 2023. https://doi.org/10.11975/j.issn.1002-6819.202305114

[14] Y. Jiang, J. Liu, J. Wang, W. Li, Y. Peng, and H. Shan, “Development of a dual-arm rapid grape-harvesting robot for horizontal trellis cultivation,” *Frontiers in Plant Science*, vol. 13, Art. no. 881904, 2022. https://doi.org/10.3389/fpls.2022.881904

[15] Harvest CROO Robotics, “Technology.” Accessed Dec. 16, 2026. https://www.harvestcroorobotics.com/technology

[16] K. Zhu *et al.*, “Advancement and field evaluation of a dual-arm apple harvesting robot,” *Smart Agricultural Technology*, vol. 12, Art. no. 101343, 2025. https://doi.org/10.1016/j.atech.2025.101343

[17] W. Huang, Z. Miao, T. Wu, Z. Guo, W. Han, and T. Li, “Design of and experiment with a dual-arm apple harvesting robot system,” *Horticulturae*, vol. 10, no. 12, Art. no. 1268, 2024. https://doi.org/10.3390/horticulturae10121268

[18] P. Zhang *et al.*, “A parallel dual-arm robotic control method of white asparagus based on moving-looking-harvesting coordination and asynchronous harvest cooperation,” *Computers and Electronics in Agriculture*, vol. 232, Art. no. 110046, 2025. https://doi.org/10.1016/j.compag.2025.110046

[19] D. Sepúlveda, R. Fernández, E. Navas, M. Armada, and P. González-de-Santos, “Robotic aubergine harvesting using dual-arm manipulation,” *IEEE Access*, vol. 8, pp. 121889-121904, 2020. https://doi.org/10.1109/ACCESS.2020.3006919